\documentclass[letterpaper]{article} 
\usepackage{aaai2027}  
\usepackage[hyphens]{url}  
\usepackage{graphicx} 
\usepackage{natbib}  
\usepackage{caption} 
\usepackage{algorithm}
\usepackage{algpseudocode}

\usepackage{amsmath}
\usepackage{amssymb}
\usepackage{amsthm}
\usepackage{bm}
\usepackage{booktabs}
\usepackage{multirow}
\usepackage{array}
\usepackage{microtype}
\usepackage{xspace}
\usepackage{subcaption}

\usepackage{longtable}

\newtheorem{proposition}{Proposition}

\newcommand{\method}{\textsc{SURE-CP}\xspace}

\usepackage{newfloat}
\usepackage{listings}
\DeclareCaptionStyle{ruled}{labelfont=normalfont,labelsep=colon,strut=off} 
\floatstyle{ruled}
\newfloat{listing}{tb}{lst}{}
\floatname{listing}{Listing}

\usepackage{booktabs}

\title{SURE-CP: Support-Driven Calibration Sharing for Grouped Conformal Prediction with Extremely Data-Scarce Classes}

\author{
    Ganlin Feng\textsuperscript{\rm 1},
    Jasper Zhongyuan Zhang\textsuperscript{\rm 2},
    Yuxi Long\textsuperscript{\rm 1},
    Lianghong Chen\textsuperscript{\rm 1},
    Wei Xu\textsuperscript{\rm 2},
    Pingzhao Hu\textsuperscript{\rm 1,2}\corresponding
}

\affiliations{
    \textsuperscript{\rm 1}Western University \\
    \textsuperscript{\rm 2}University of Toronto\\
    gfeng23@uwo.ca, phu49@uwo.ca
    
}

\begin{document}

\maketitle

\begin{abstract}
Conformal prediction provides finite-sample prediction sets with marginal coverage guarantees under exchangeability. In many-class classification with only a few calibration examples per class, class-specific thresholds are unstable, whereas a global threshold ignores heterogeneous class difficulty. We propose \textbf{\method}, a support-driven framework for grouped conformal prediction under extreme data scarcity. \method learns a calibration-sharing structure from a separate support set, then pools calibration scores within the resulting groups to estimate group-specific thresholds while preserving the split-conformal procedure. Experiments across six balanced many-class benchmarks and three conformal scores show improved empirical class-level reliability. Across the six benchmarks,  \method reduces the fraction of under-covered classes by 16.5\% over Standard CP and 6.6\% over Clustered CP, and reduces the mean undercoverage gap by 26.5\% and 12.4\%, respectively, while maintaining competitive coverage--efficiency trade-offs. These results support support-driven calibration sharing as an effective strategy for conformal prediction with extremely scarce calibration data.
\end{abstract}

\section{Introduction}

Conformal prediction (CP) equips a trained classifier with set-valued predictions that achieve finite-sample marginal coverage under exchangeability~\citep{vovk2005,lei2018}. Popular multi-class methods mainly differ in how nonconformity scores are constructed, but all ultimately rely on a held-out calibration set to estimate conformal quantile thresholds~\citep{romano2020aps,angelopoulos2021raps}. While effective with sufficient calibration data, many modern recognition problems involve hundreds of balanced classes with only one or two calibration examples per class~\citep{pmlr-v70-guo17a}. In this extremely data-scarce regime, the central challenge is no longer score design, but how scarce calibration evidence should be shared while maintaining class-level reliability~\citep{angelopoulos2021intro}.

\begin{figure}[h]
    \centering
    \includegraphics[width=\linewidth]{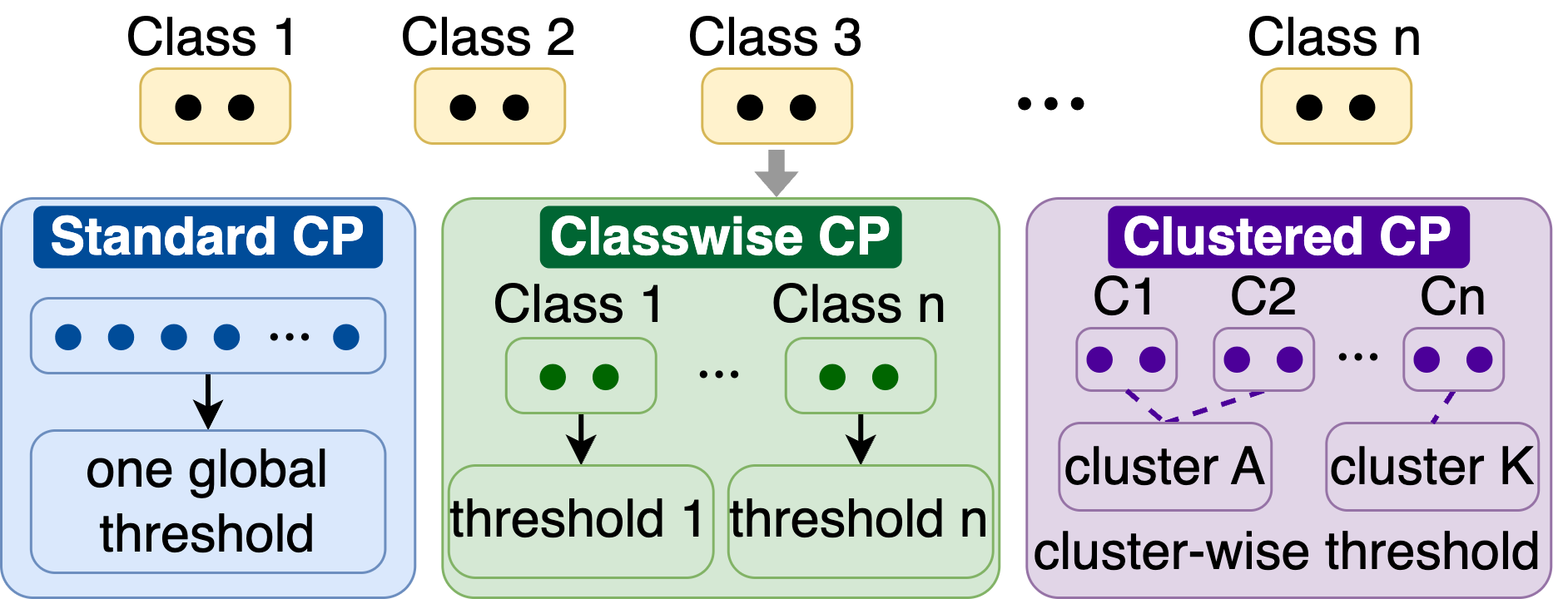}
    \caption{Comparison of calibration strategies in conformal prediction under general classification tasks.}
    \label{fig:motivation}
\end{figure}

Standard split conformal prediction pools calibration scores across all classes, yielding stable threshold estimates but ignoring heterogeneous class difficulty~\citep{10.1007/3-540-36755-1_29}. Conversely, classwise conformal prediction estimates one threshold per class~\citep{vovk2012conditional}, yet becomes unreliable when only a few calibration examples are available. Group-wise calibration provides a practical compromise by allowing related classes to share calibration evidence. Existing clustered conformal methods learn such groups directly from calibration-score statistics~\citep{ding2023clustered, papaioannou2026robust}. Under limited calibration data, however, the same scarce calibration samples must determine the grouping and estimate conformal thresholds, coupling structure learning with threshold estimation on the same limited data. Figure~\ref{fig:motivation} summarizes the limitations of existing conformal prediction strategies under this setting.

A key observation is that determining which classes should share calibration evidence is fundamentally different from estimating conformal thresholds. Before calibration, a trained classifier already captures informative structural relationships among classes through its behavior on a small support set, including prediction confidence, ranking, uncertainty, and confusion patterns~\citep{3327345.3327458, prototypical2017}. 
Classes with similar reliability characteristics are natural candidates for calibration sharing, and these support-derived relationships provide a principled basis for constructing the group without using calibration scores.

Motivated by this observation, we propose \textbf{\method}, a support-driven framework for conformal prediction with extremely data-scarce classes. \method first estimates class-level structural reliability from the support set and uses it to construct a fixed calibration-sharing structure. Calibration scores are then pooled only within each group to estimate group-specific conformal thresholds, preserving the standard split conformal calibration protocol while remaining compatible with existing score families.

Our main contributions are summarized as follows:

\begin{itemize}

\item We formulate balanced many-class conformal prediction with extreme data scarcity as a \textbf{support-driven calibration-sharing} problem, shifting the focus from designing how calibration thresholds are shared to how scarce calibration evidence should be shared across classes.

\item We propose \textbf{\method}, a support-driven structural reliability framework that characterizes class-level model behavior from support data using reliability-aware structural representations independent of conformal calibration.

\item We enable \textbf{adaptive calibration sharing} by assigning group-specific conformal thresholds based on the support-derived calibration-sharing structure, improving class-level reliability under data-scarce regimes.

\end{itemize}

\section{Related Work}

\paragraph{Conformal prediction under limited calibration.}

CP provides distribution-free coverage guarantees by calibrating prediction sets on a held-out calibration set~\citep{vovk2005,lei2018,angelopoulos2021intro}. Recent conformal prediction methods for classification, including Least Ambiguous Classifier (LAC),
Adaptive Prediction Sets (APS), and Regularized Adaptive Prediction Sets (RAPS), mainly differ in the construction of nonconformity scores while relying on the same split-conformal calibration procedure~\citep{Sadinle02012019,romano2020aps,angelopoulos2021raps}. However, these methods assume that sufficient calibration samples are available to estimate reliable quantiles. When calibration data become extremely scarce, empirical quantiles exhibit high variance and prediction sets become unstable, motivating recent research on improving calibration procedures under limited calibration.

\paragraph{Group-wise calibration under scarce data.}

Several recent studies improve calibration efficiency by sharing calibration information across related groups. Clustered Conformal Prediction clusters labels with similar empirical nonconformity-score distributions and performs calibration at the cluster level, substantially reducing quantile estimation variance in many-class problems with limited calibration samples~\citep{ding2023clustered}. Subsequent work extends this idea to structured groups, including municipality-level prediction intervals~\citep{hjort2024clustered}, protected-group conformal inference using surrogate-assisted clustering~\citep{gao2025sagcci}, and adaptive heterogeneous partitions with variable group sizes for improved conditional calibration~\citep{martinezgil2024homogeneous}. Collectively, these methods demonstrate that sharing calibration information across related groups can substantially improve calibration efficiency under data scarcity.

\paragraph{Adaptive conformal calibration.}

Beyond calibration sharing, another line of work improves conformal prediction under heterogeneous data distributions through adaptive calibration strategies~\citep{NEURIPS2019_5103c358}. RC3P introduces class-aware calibration mechanisms to improve reliability in long-tailed and many-class classification settings by calibrating different classes differently~\citep{shi2024conformal}. Related work further improves calibration quality through adaptive conformity-score transformations and quantile estimation for conditional conformal prediction~\citep{plassier2025rectifying, NEURIPS2019_5103c358}. Collectively, these methods demonstrate that adaptive calibration strategies can substantially improve conformal prediction under heterogeneous and low-data settings~\citep{barber2023conformal}.

\section{Methodology}

\subsection{Problem Setup}

\begin{figure*}[t]
\centering
\includegraphics[width=\textwidth]{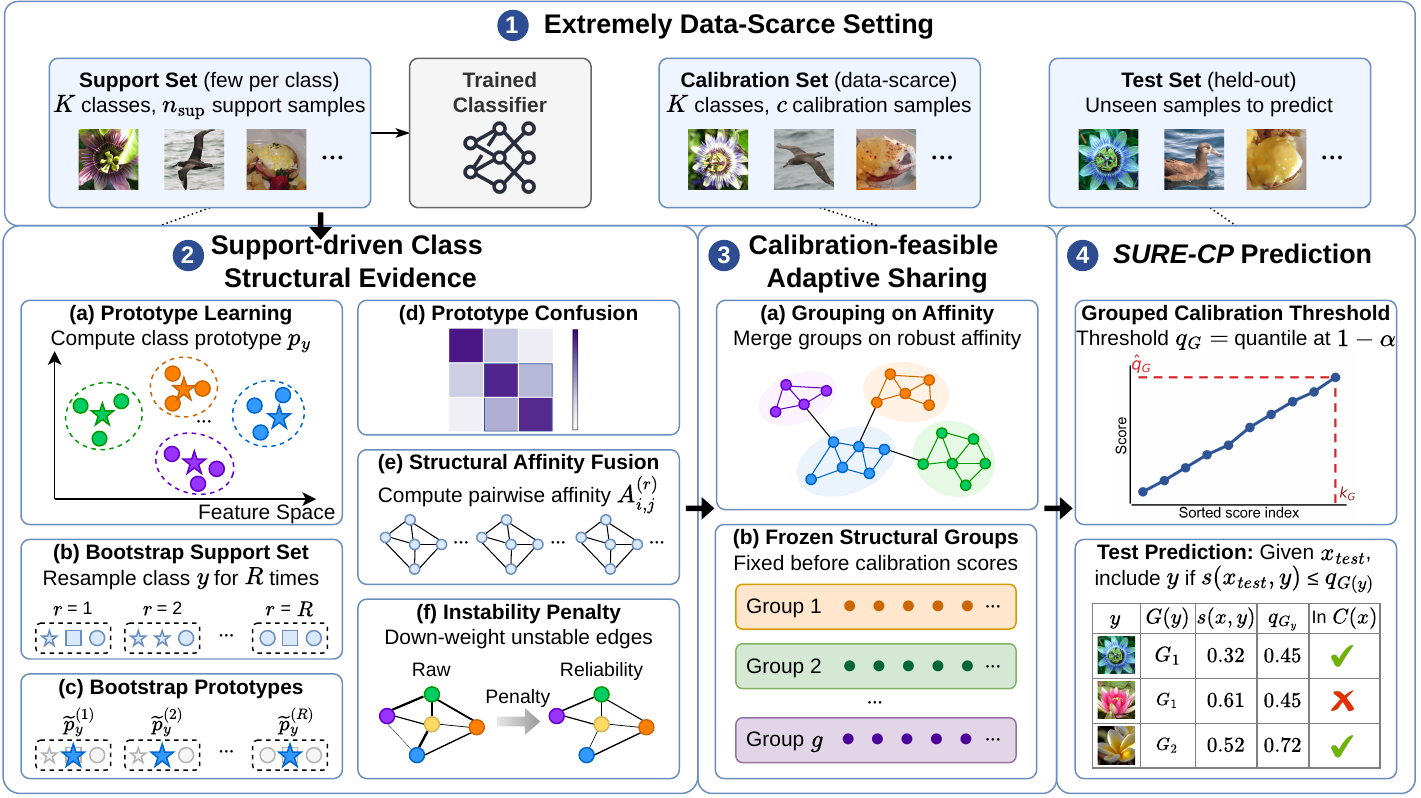}
\caption{
  \textbf{Overall pipeline of \method}. \method first learns support-driven structural relationships among classes, then constructs frozen calibration-sharing groups before performing standard group-wise conformal calibration and prediction.}
\label{fig:pipeline}
\end{figure*}

Let $\mathcal{Y}=\{1,\ldots,K\}$ be the label space and let $f(x)\in[0,1]^K$ be a fixed classifier. We consider an extremely data-scarce setting with three disjoint labeled sets: a support set
$\mathcal{D}_{\mathrm{sup}}$, a calibration set $\mathcal{D}_{\mathrm{cal}}=\{(x_i,y_i)\}_{i=1}^n$, and a test set. The support set is used to learn a label partition $g:\mathcal{Y}\rightarrow\{1,\ldots,M\}$, while the calibration set is used only after the partition has been fixed to compute conformal thresholds.

Given a nonconformity score $s(x,y)$ and a fixed partition $g$, the calibration
scores assigned to group $m$ are
\begin{equation}
\mathcal{S}_m
=
\bigl(s(x_i,y_i)\bigr)_{i:\,g(y_i)=m}.
\end{equation}
Let $n_m=|\mathcal{S}_m|$. The group-wise conformal threshold is the
$k_m$-th order statistic, where
\begin{equation}
k_m=\left\lceil (n_m+1)(1-\alpha)\right\rceil .
\end{equation}
If $k_m>n_m$, we set $\hat q_{m,\alpha}=+\infty$, as in exact split conformal
classification. The prediction set is
\begin{equation}
\mathcal{C}(x)
=
\{y\in\mathcal{Y}:s(x,y)\leq \hat q_{g(y),\alpha}\}.
\end{equation}

\begin{algorithm}[ht]
\caption{Overview of \method}
\label{alg:surecp}
\begin{algorithmic}[1]
\Require
$\mathcal D_{\mathrm{sup}}$,
$\mathcal D_{\mathrm{cal}}$,
$s(\cdot,\cdot)$,
$\alpha$.

\Ensure
$C(x)$.

\State Compute
$A^{\mathrm{sure}}$
from
$\mathcal D_{\mathrm{sup}}$ (Eqs.~8--13).

\State Compute
$L_{\rho,c}$.

\State
$\mathcal P
\leftarrow
\mathrm{Group}(A^{\mathrm{sure}},L_{\rho,c})$ (Eq.~6).

\State
Freeze
$\mathcal P$
and obtain
$g:\mathcal Y\rightarrow\{1,\ldots,M\}$.

\For{$G_m\in\mathcal P$}
    \State
    $\mathcal S_m
    \leftarrow
    \bigl(s(x_i,y_i)\bigr)_{i:\,g(y_i)=m}$.
    \State
    Compute
    $\widehat q_{m,\alpha}$
    from
    $\mathcal S_m$.
\EndFor

\State
Return
$
C(x)
=
\{y\in\mathcal Y:
s(x,y)\le
\widehat q_{g(y),\alpha}\}.
$
\end{algorithmic}
\end{algorithm}

Figure~\ref{fig:pipeline} and Algorithm~\ref{alg:surecp} summarize \method. The central problem is to learn $g$ before calibration, so that labels sharing a threshold have related classifier behavior while each group contains enough calibration scores to produce a valid quantile estimate.
More details of the complete algorithm are provided in Appendix~\ref{app:overall-algorithm}.

\subsection{Quantile Resolution Bottleneck}

The data-scarce regime creates a discrete quantile bottleneck. Suppose the calibration set is balanced with $c$ calibration examples per class, as in our low-shot calibration protocol. A classwise threshold then has only $c$ calibration scores. At $\alpha=0.10$ and $c=2$, the required conformal index is
\begin{equation}
\left\lceil (2+1)(1-0.10)\right\rceil=3,
\end{equation}
which exceeds the two available scores and therefore gives an infinite threshold.

Pooling all labels avoids this pathology but removes class specificity. If a group $G$ contains $|G|$ classes, then it has $c|G|$ calibration scores under the balanced protocol, and its quantile grid resolution is
\begin{equation}
\Delta(G)=\frac{1}{c|G|+1}.
\end{equation}
Given a maximum tolerated resolution $\rho$, we require
\begin{equation}
\Delta(G)\leq \rho,
\quad\text{or}\quad
|G|\geq
L_{\rho,c}
=
\left\lceil \frac{1/\rho-1}{c}\right\rceil .
\end{equation}
We use $\rho=0.05$ throughout. Under our main setting with $c=2$, this gives $L_{\rho,c}=10$, so each group must contain at least $10$ classes. Thus the minimum group size is derived from conformal quantile feasibility rather than selected as a purely external clustering hyperparameter.

\subsection{Support-Driven Structural Reliability Graph}

We construct the label partition using only support examples. Let $z=\psi(x)/\|\psi(x)\|_2$ denote the normalized feature representation from the fixed backbone $\psi$. For each class $y$, let
$\mathcal{Z}_y=\{z_{y,j}\}_{j=1}^{n_{\mathrm{sup}}}$ be its support features and define the class prototype
\begin{equation}
p_y
=
\frac{\sum_{j=1}^{n_{\mathrm{sup}}} z_{y,j}}
{\left\|\sum_{j=1}^{n_{\mathrm{sup}}} z_{y,j}\right\|_2}.
\end{equation}
The support graph combines prototype geometry with a prototype-induced confusion surrogate. We generate $R$ bootstrap replicates by drawing, for each class $y$, a weight vector
$\mathbf{w}_y^{(r)} \sim \operatorname{Dirichlet}(\mathbf{1})$ over its support examples and computing the corresponding normalized weighted prototype $\tilde p_y^{(r)}$, $r=1,\ldots,R$. 
The prototype affinity is
\begin{equation}
A^{\mathrm{proto},(r)}_{ij}
=
\frac{1+\langle \tilde p_i^{(r)},\tilde p_j^{(r)}\rangle}{2}.
\end{equation}
The detailed Dirichlet bootstrap construction and normalized prototype definition are provided in Appendix~\ref{app:bootstrap-reliability}.

Within each bootstrap replicate $r$, we score each bootstrap prototype against all bootstrap prototypes to obtain a structural ambiguity distribution with temperature $\tau$:
\begin{equation}
\tilde h_y^{(r)}
=
\operatorname{softmax}
\left(
\left\{
\frac{
\langle
\tilde p_y^{(r)},
\tilde p_k^{(r)}
\rangle
}{
\tau
}
\right\}_{k=1}^K
\right).
\end{equation}
This distribution is not the empirical confusion matrix of $f$; rather, it is a support-only surrogate for the classes that are structurally confusable under the learned representation. The corresponding confusion-surrogate affinity is
\begin{equation}
A^{\mathrm{conf},(r)}_{ij}
=
1-\frac{\operatorname{JS}(\tilde h_i^{(r)},\tilde h_j^{(r)})}{\log 2},
\end{equation}
where $\operatorname{JS}$ is the Jensen--Shannon divergence~\citep{lin1991divergence}. 
While prototype affinity captures direct geometric proximity, confusion-profile affinity captures higher-order compatibility patterns relative to all classes. JS divergence provides a symmetric and bounded comparison of these patterns without requiring a predefined ground metric over labels.
The bootstrap
affinity is
\begin{equation}
A^{(r)}_{ij}
=
\lambda_p A^{\mathrm{proto},(r)}_{ij}
+
\lambda_c A^{\mathrm{conf},(r)}_{ij},
\quad
\lambda_p+\lambda_c=1.
\end{equation}
Averaging over bootstrap replicates gives a mean affinity $\bar A_{ij}$, and the bootstrap standard deviation (std) gives an edge uncertainty $U_{ij}$ of the affinity graph. Further details on the prototype affinity, confusion-profile affinity, edge uncertainty, and within-class instability penalty are in Appendix~\ref{app:structural-components}.

We further estimate within-class instability from support features:
\begin{equation}
v_y
=
\frac{1}{|\mathcal{Z}_y|}
\sum_{z\in\mathcal{Z}_y}
\left(1-\langle z,p_y\rangle\right).
\end{equation}
The final structural reliability affinity is
\begin{equation}
A^{\mathrm{sure}}_{ij}
=
\operatorname{clip}
\left(
\bar A_{ij}
-
\gamma_u U_{ij}
-
\gamma_v\frac{v_i+v_j}{2},
0,1
\right),
\end{equation}
with $A^{\mathrm{sure}}_{ii}=1$. This downweights edges that are either bootstrap-unstable or involve classes whose few support examples are internally inconsistent.

\subsection{Calibration-Feasible Adaptive Grouping}

Given $A^{\mathrm{sure}}$, we construct a support-only partition by greedy feasibility-constrained merging. Starting from singleton labels, we repeatedly merge compatible groups until every group satisfies $|G|\geq L_{\rho,c}$. For two groups $G_a$ and $G_b$, their compatibility is the average cross-group structural reliability affinity:
\begin{equation}
B(G_a,G_b)
=
\frac{1}{|G_a||G_b|}
\sum_{i\in G_a}\sum_{j\in G_b}
A^{\mathrm{sure}}_{ij}.
\end{equation}
At each step, among eligible pairs involving at least one undersized group, we merge the pair with the largest $B(G_a,G_b)$, subject to an optional maximum group size. This greedily constructs a calibration-feasible grouping while preserving high support-derived structural affinity.
The complete greedy merging procedure and its stopping conditions are provided in Appendix~\ref{app:adaptive-grouping}.

After all groups satisfy the minimum resolution constraint, the resulting
partition is fixed and is not modified using calibration labels or calibration scores. This separation is essential: the support set determines which labels share a threshold, while the calibration set determines only the numerical threshold assigned to each fixed group.

\subsection{Score-Agnostic Calibration}

After grouping, the same support-derived partition can be paired with any
classification conformal score. We evaluate three standard scores. For LAC,
\begin{equation}
s_{\mathrm{LAC}}(x,y)=1-f_y(x).
\end{equation}
For APS, let $\pi_x$ sort labels in decreasing probability and let $r_x(y)$ be
the rank of label $y$. Then
\begin{equation}
s_{\mathrm{APS}}(x,y)
=
\sum_{j=1}^{r_x(y)} f_{\pi_x(j)}(x).
\end{equation}
For RAPS, we add a rank penalty:
\begin{equation}
s_{\mathrm{RAPS}}(x,y)
=
s_{\mathrm{APS}}(x,y)
+
\lambda_{\mathrm{reg}}
\max\{r_x(y)-k_{\mathrm{reg}},0\}.
\end{equation}
For each score family, calibration scores are computed only after the partition has been fixed, and each group receives its own split-conformal threshold.

\subsection{Validity}

The proposed method does not claim exact class-conditional coverage. Conditional on the support set, however, the learned partition is fixed before calibration. Therefore, for any fixed group $m$, if the calibration examples in group $m$ and a future test example conditional on $g(Y_{n+1})=m$ are exchangeable, the standard split-conformal rank argument gives finite-sample group-conditional coverage:
\begin{equation}
\Pr\{Y_{n+1}\in\mathcal{C}(X_{n+1})
\mid g(Y_{n+1})=m,\mathcal{D}_{\mathrm{sup}}, \mathcal U\}
\geq
1-\alpha .
\end{equation}

The guarantee is group-conditional rather than class-conditional and relies on within-group exchangeability. Specifically, conditional on the support set and on $g(Y_{n+1})=m$, the calibration examples assigned to group $m$ and the future test example must be exchangeable with respect to the conformity scores. Using a fixed or balanced number of calibration examples per class does not, by itself, ensure this condition when class-conditional score distributions differ. Accordingly, our experiments provide empirical evidence of coverage reliability under the evaluated stratified protocol, rather than a direct validation of an unconditional finite-sample guarantee. Formal propositions and proofs are provided in Appendix~\ref{app:theory}.

\begin{table*}[t]
\centering
{
\small
\begin{tabular*}{\textwidth}{@{\extracolsep{\fill}}llcccc@{}}
\toprule
Dataset
& Method
& Set Size
& Frac. Below Target $\downarrow$
& Mean Undercoverage Gap $\downarrow$
& Marginal Cov. \\
\midrule
CIFAR-100
& Standard
& 25.37
& 0.3258
& 0.0288
& 0.9071 \\
& Clustered CP
& 30.90
& 0.2908
& 0.0263
& 0.9167 \\
& Fuzzy-Q
& 24.22
& 0.4317
& 0.0452
& 0.8840 \\
& RandM
& 29.59
& \underline{0.2843}
& \underline{0.0256}
& 0.9167 \\
& \textbf{\method}
& 32.40
& \textbf{0.2542}
& \textbf{0.0216}
& 0.9233 \\
\midrule
TinyImageNet-100
& Standard
& 24.77
& 0.3142
& 0.0289
& 0.9083 \\
& Clustered CP
& 31.43
& \textbf{0.2492}
& \underline{0.0241}
& 0.9229 \\
& Fuzzy-Q
& 23.48
& 0.4217
& 0.0480
& 0.8811 \\
& RandM
& 29.20
& 0.2803
& 0.0265
& 0.9166 \\
& \textbf{\method}
& 28.76
& \underline{0.2658}
& \textbf{0.0236}
& 0.9191 \\
\midrule
CUB-100
& Standard
& 15.89
& 0.2733
& 0.0325
& 0.9146 \\
& Clustered CP
& 18.85
& 0.2808
& 0.0341
& 0.9157 \\
& Fuzzy-Q
& 14.98
& 0.3542
& 0.0393
& 0.8992 \\
& RandM
& 18.39
& \underline{0.2409}
& \underline{0.0283}
& 0.9239 \\
& \textbf{\method}
& 19.53
& \textbf{0.2250}
& \textbf{0.0232}
& 0.9312 \\
\midrule
Flowers-100
& Standard
& 21.91
& 0.2775
& 0.0450
& 0.9102 \\
& Clustered CP
& 22.28
& \underline{0.2433}
& \underline{0.0315}
& 0.9208 \\
& Fuzzy-Q
& 20.40
& 0.3233
& 0.0466
& 0.8973 \\
& RandM
& 22.59
& 0.2520
& 0.0402
& 0.9164 \\
& \textbf{\method}
& 22.95
& \textbf{0.2333}
& \textbf{0.0307}
& 0.9294 \\
\bottomrule
\end{tabular*}
}
\caption{Benchmark results at $\alpha=0.10$, averaged over LAC, APS, and RAPS. RandM stands for Random Matched. \textbf{Bold} and \underline{underlined} values denote the best and second-best values for the two reliability-error metrics within each dataset.}
\label{tab:benchmark_results}
\end{table*}

\section{Experiments}
\label{sec:experiment}

\subsection{Experimental Setup}

\paragraph{Datasets and splits.}
We evaluate \method on six image classification benchmarks under a balanced 100-class protocol, including \textit{CIFAR-100}~\citep{krizhevsky2009learning}, \textit{TinyImageNet-100}~\citep{le2015tiny}, \textit{CUB-100}~\citep{WahCUB_200_2011}, \textit{Flowers-100}~\citep{nilsback2008automated}, \textit{Food-100}~\citep{bossard14}, and \textit{Caltech-100}~\citep{li_andreeto_ranzato_perona_2022}. For datasets with more than 100 labels, we use a fixed 100-class subset shared across all methods and random seeds. 
For each class, three images are used as support and two as calibration examples. The same support examples are used for classifier training and structural grouping, requiring no additional labeled data for constructing the partition. All calibration examples remain available for conformal threshold estimation in \method.
The resulting balanced calibration set contains 200 calibration examples for each 100-class experiment. All methods are evaluated using identical support, calibration, and test splits for each random seed. Detailed dataset descriptions and splitting protocols are provided in Appendix~\ref{app:datasets}.

\paragraph{Baselines.}
We compare \method against several baseline methods: \underline{Standard CP}~\citep{vovk2005}, which estimates a single threshold from all calibration scores; \underline{Clustered CP}~\citep{ding2023clustered}, a grouped conformal baseline that clusters labels before estimating group-wise thresholds; \underline{Fuzzy-Q} and \underline{Interp-Q}~\citep{ding2026conformal}, which adapt conformal quantile estimation to improve calibration under limited data; and \underline{Random Matched (RandM)}, a control baseline that preserves the identical calibration-group size profile as \method while randomly reassigning classes to groups. Results for RandM are averaged over 100 independent random assignments to reduce sampling variability. Classwise CP is omitted because data-scarce per-class calibration results in trivial prediction sets. Baseline implementation details and complete benchmark results are provided in Appendix~\ref{app:baseline_details} and~\ref{app:per-dataset}, respectively.

\paragraph{Metrics.}
We evaluate aggregate validity, efficiency, and class-level reliability. Let $\mathcal{T}=\{(X_i,Y_i)\}_{i=1}^{N}$ be the test set, $\mathcal{C}(X_i)$ denote the CP set for input $X_i$, and $\widehat{\mathrm{Cov}}_y$ denote empirical coverage on test examples from class $y$, the metrics are provided in Table~\ref{tab:metrics}~\citep{ding2023clustered}.

\begin{table}[ht]
\centering
\begin{tabular}{ll}
\toprule
Metric & Definition \\
\midrule
MarginalCov &
$\frac{1}{N}\sum_{i=1}^{N}\mathbf{1}\{Y_i\in\mathcal{C}(X_i)\}$ \\
AvgSize &
$\frac{1}{N}\sum_{i=1}^{N}|\mathcal{C}(X_i)|$ \\
FracBelow &
$\frac{1}{K}\sum_{y=1}^{K}\mathbf{1}\{\widehat{\mathrm{Cov}}_y<1-\alpha\}$ \\
UnderCovGap &
$\frac{1}{K}\sum_{y=1}^{K}\max\{0,(1-\alpha)-\widehat{\mathrm{Cov}}_y\}$ \\
\bottomrule
\end{tabular}
\caption{Main evaluation metrics.}
\label{tab:metrics}
\end{table}

\paragraph{Implementation.}
All methods use the same ImageNet-pretrained DenseNet-169~\citep{huang2017densenet} backbone. L2-normalized penultimate-layer features are used to construct the structural reliability graph. The partition is constructed once per support split and reused across LAC, APS, and RAPS. We use 128 Dirichlet-bootstrap replicates and shared hyperparameters across all datasets. Results are averaged across random seeds. Complete hyperparameter settings, seeds, and computing infrastructure are provided in Appendix~\ref{app:reproducibility}.

\begin{figure*}[t]
    \centering

    \includegraphics[width=\textwidth]{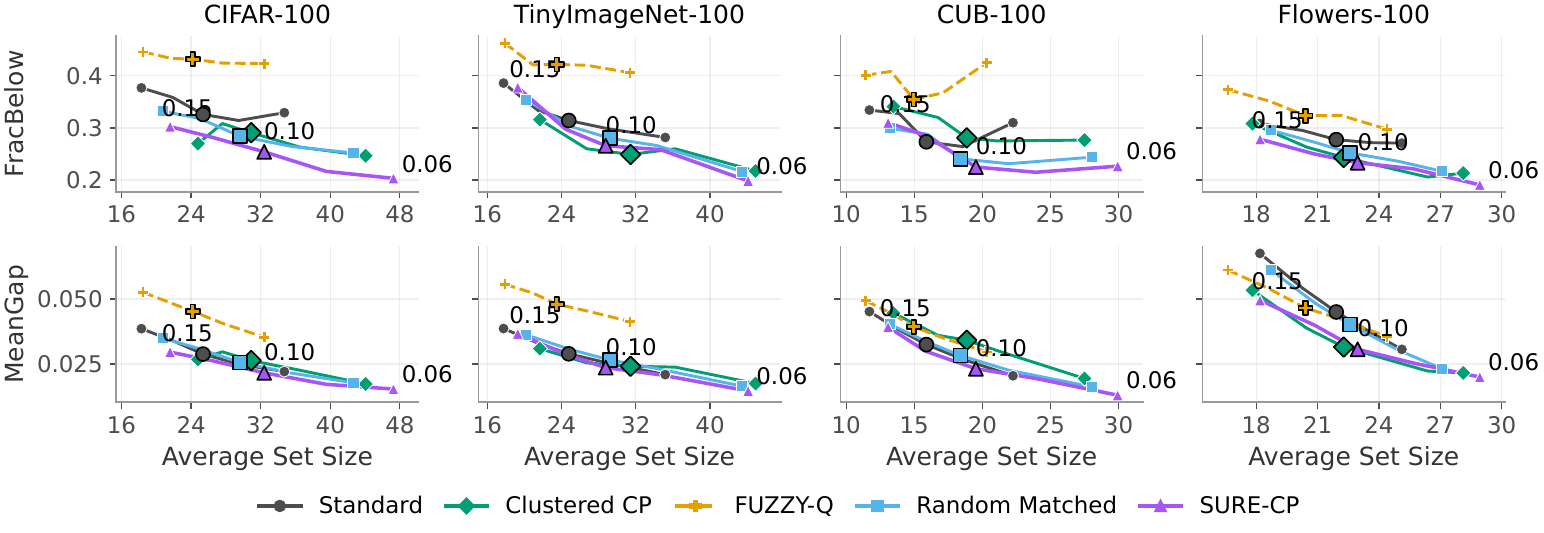}
    \caption{Reliability--efficiency trade-off across four benchmark datasets. The top and bottom rows show FracBelow and MeanGap, respectively, versus average prediction-set size. Markers denote $\alpha \in \{0.15, 0.10, 0.06\}$ (larger at $\alpha=0.10$).}
    \label{fig:trade-off}

    \medskip

    \includegraphics[width=\textwidth]{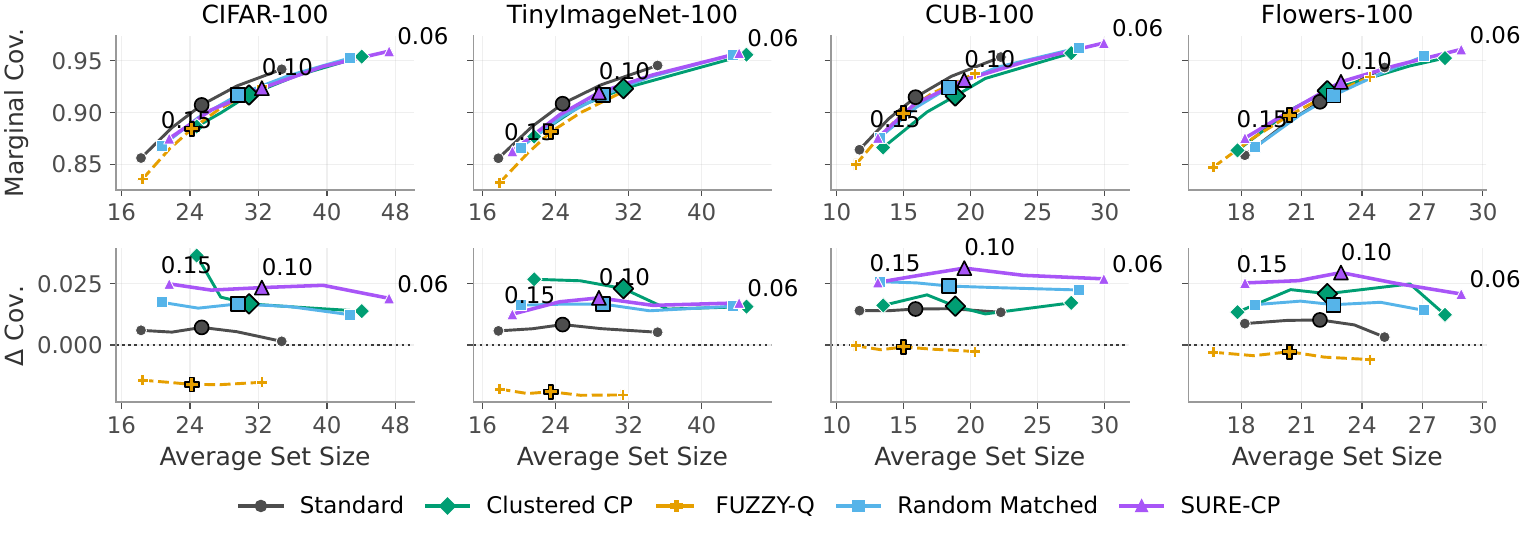}
    \caption{Marginal coverage sensitivity across four benchmark datasets. The top and bottom rows show realized marginal coverage and its deviation from the nominal target, respectively, versus average prediction-set size. Markers denote $\alpha \in \{0.15, 0.10, 0.06\}$ (larger at $\alpha=0.10$), with numeric labels for \method only.}
    \label{fig:sensitivity}

\end{figure*}

\subsection{Overall Performance}
\label{sec:overall_results}
Table~\ref{tab:benchmark_results} reports the four main benchmark results of \method and baselines at the nominal significance level $\alpha=0.10$. Full benchmark results, trade-off analyses, per-score results, and alternative backbone evaluations are provided in Appendix~\ref{app:full-results}. Across the four datasets, \method consistently provides the strongest class-level reliability among all competing methods. It achieves the lowest mean undercoverage gap on every dataset and the lowest fraction of classes below the target coverage on three of the four datasets.

The only exception is TinyImageNet-100, where Clustered CP achieves a slightly lower fraction below target (0.2492 versus 0.2658), whereas \method still attains the smallest mean undercoverage gap (0.0236 versus 0.0241). In addition, the realized marginal coverage of \method remains comparable to or slightly higher than competing approaches across all datasets, indicating that the improvement in class-level reliability is not achieved by sacrificing overall coverage.

Compared with the RandM baseline, which preserves the identical calibration-group size profile while randomly assigning classes to groups, \method consistently achieves lower fractions of undercovered classes and smaller mean undercoverage gaps across all datasets. This demonstrates that the observed gains arise from support-driven class assignment rather than merely partitioning classes into calibration groups.

Overall, \method provides improved empirical class-level reliability across the evaluated benchmarks. Paired statistical tests indicate significant improvements over Standard CP and RandM, whereas improvements over Clustered CP are modest and not statistically significant. Unlike Clustered CP, \method retains all calibration examples for final threshold estimation without requiring a calibration-based clustering stage. Appendix~\ref{app:stability} additionally reports confidence intervals, paired tests, and a two-sided coverage-gap analysis.

\subsection{Reliability--Efficiency Trade-off}
Rather than focusing on a single nominal significance level, we evaluate each method across the evaluated operating range. Figure~\ref{fig:trade-off} shows the reliability--efficiency trade-off across different significance levels. Across the four datasets, \method generally achieves lower FracBelow and MeanGap at comparable prediction-set sizes, although the curves overlap in some operating regimes. For comparable prediction-set sizes, \method achieves both smaller fractions of undercovered classes and lower mean undercoverage gaps than the baselines at the evaluated operating points. These improvements are observed across conservative and aggressive operating points rather than only at a single significance level.

To isolate the effect of calibration sharing from differences in prediction-set size and marginal coverage, we additionally compare methods under matched conditions (Appendix~\ref{app:matched}). On CIFAR-100, \method reduces FracBelow and MeanGap relative to Clustered CP by 0.0317 and 0.0036 at matched prediction-set size, and by 0.0277 and 0.0034 at matched marginal coverage, respectively. These results indicate that the observed reliability gains are not explained solely by larger prediction sets or higher marginal coverage.

\subsection{Marginal Coverage Sensitivity}
To examine whether the observed improvements arise simply from differences in realized marginal coverage, Figure~\ref{fig:sensitivity} reports both realized marginal coverage and the difference between the realized and nominal marginal coverage across different significance levels. The compared methods achieve highly similar marginal coverage throughout the evaluated operating range, and the differences from the nominal target remain small across methods. These results show that the class-level improvements of \method reported above are achieved under comparable overall marginal coverage.

\subsection{Effect of Adaptive Calibration Sharing}

\begin{figure}[ht]
    \centering
    \includegraphics[width=0.93\columnwidth]{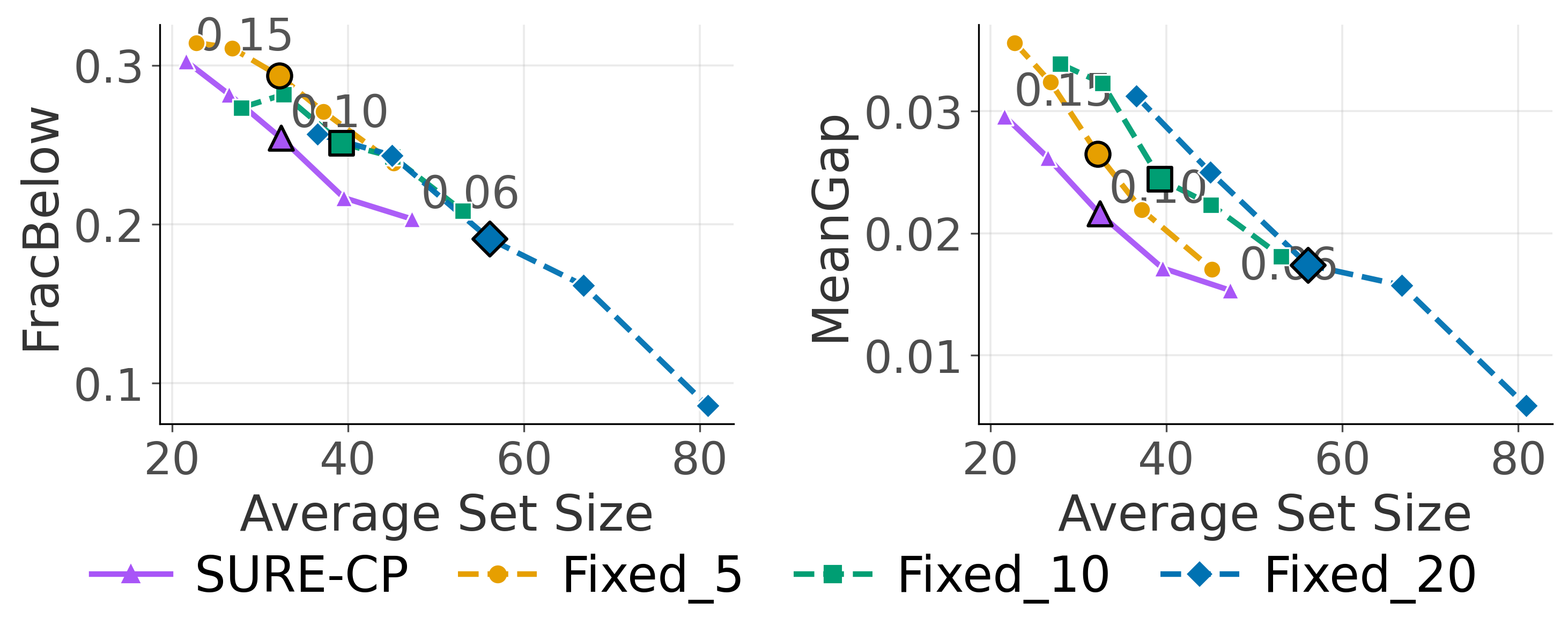}
    \caption{
        Reliability-efficiency trade-off between  \method and fixed group-count strategies for structural sharing groups on CIFAR-100.
    }
\label{fig:sharing_tradeoff}
\end{figure}

We compare \method with fixed calibration-sharing strategies using a fixed number of groups (5, 10, and 20) in Figure~\ref{fig:sharing_tradeoff}. Across different significance levels, \method consistently achieves a more favorable trade-off between prediction set size and class-level reliability. For a given average set size, \method produces fewer classes below the target coverage and a smaller mean undercoverage gap than fixed sharing strategies. These results suggest that adapting the sharing level to support-derived class reliability is more effective than applying a uniform sharing level to all classes.

\subsection{Ablation Study on \method Components}

\begin{figure}[ht]
    \centering
    \includegraphics[width=0.93\columnwidth]{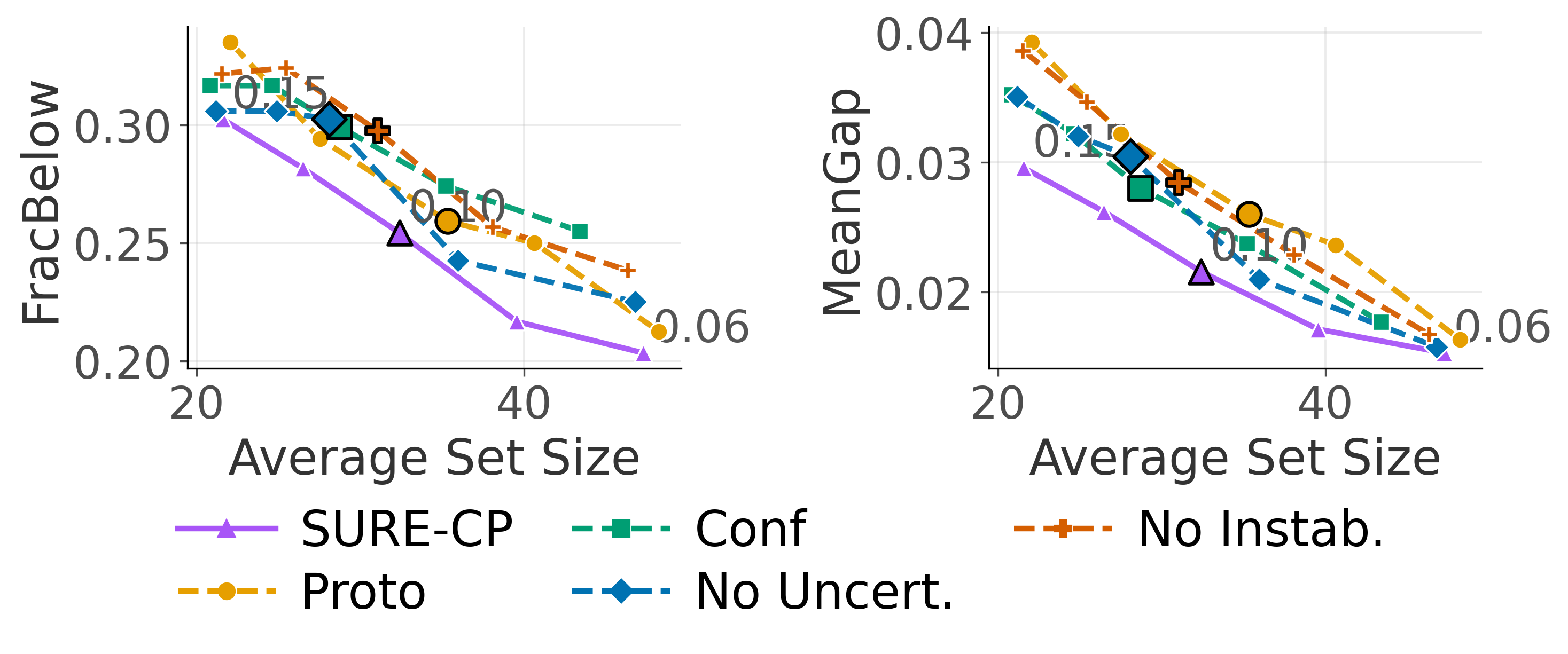}
    \caption{Reliability-efficiency trade-off between  \method and variants on CIFAR-100.}
    \label{fig:ablation}
\end{figure}

Figure~\ref{fig:ablation} evaluates the contribution of each component in \method by comparing the reliability--efficiency trade-off achieved by different ablated variants. Using only prototype affinity or only confusion-profile affinity shifts the trade-off away from that of the full method, indicating that the two structural cues provide complementary information for calibration sharing. Removing either the pairwise uncertainty penalty ($U_{ij}$) or the within-class instability penalty ($v_y$) similarly degrades performance, leading to larger fractions of undercovered classes and larger mean undercoverage gaps. The advantage of \method is observed across multiple significance levels rather than being confined to a single operating point. These results support the contribution of the reliability-aware refinement for constructing robust calibration-sharing structures from scarce data. Additional structural validation and grouping controls are provided in Appendix~\ref{app:heldout-validation}--~\ref{app:grouping-controls}, while cross-dataset ablations and distance metric sensitivity analyses are provided in Appendix~\ref{app:ablation_tradeoff}--~\ref{app:distance_sensitivity}.

\subsection{Real-World Low-Resource Case Study}

\begin{figure}[ht]
    \centering
    \includegraphics[width=0.93\columnwidth]{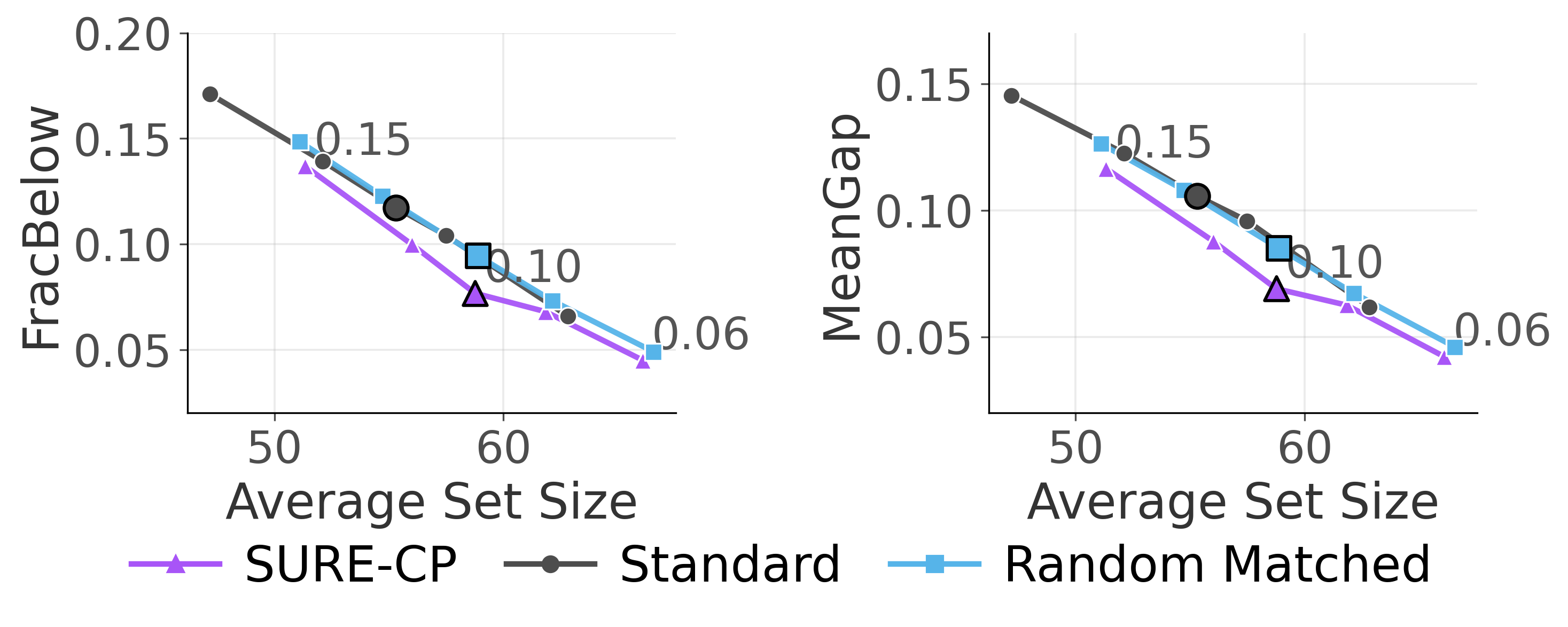}
    \caption{Coverage--efficiency trade-off on RDFace.}
    \label{fig:rdface_results}
\end{figure}

We evaluate \method on RDFace~\citep{rdface2026}, a real-world rare disease benchmark with extreme data scarcity. Using 76 classes with five images each, we assign three support, one calibration, and one test example per class. As shown in Figure~\ref{fig:rdface_results}, \method achieves lower FracBelow and MeanGap than Standard CP and RandM with a comparable prediction-set size. Given the single test example per class, we interpret RDFace as a data-scarcity stress test. Additional details are provided in Appendix~\ref{app:real_world}.

\section{Conclusion}

We presented \method, a support-driven calibration-sharing framework for conformal prediction with extremely data-scarce classes. By learning the calibration-sharing structure from support data before calibration, \method pools scarce calibration evidence while preserving the standard split-conformal procedure. Experiments on balanced many-class benchmarks demonstrate improved empirical class-level reliability with comparable marginal coverage and prediction-set size, while the case study examines the coverage--efficiency trade-off under extreme real-world data scarcity.
The effectiveness of \method depends on the quality and representativeness of the support-derived feature structure, and its group-conditional guarantee relies on within-group exchangeability (Appendix~\ref{app:limitations}). Developing more robust representations and stronger theoretical understanding of support-driven calibration sharing remain important directions for future work.

\clearpage

\section*{Ethical Statement}
All data collection procedures were approved by the Western University Health Science Research Ethics Board (HSREB) (Reference No. 2023-122744-77394). Facial photographs of children with rare diseases were collected from publicly available sources, including the published literature and foundation websites.

\section*{Acknowledgements}
This work was supported in part by the Canada Research Chairs Tier II Program (CRC-2021-00482) and the Canada Foundation for Innovation John R. Evans Leaders Fund (JELF) program (\#43481). The authors gratefully acknowledge the sources of the facial photographs used in this study. The authors also acknowledge the Digital Research Alliance of Canada and Compute Canada for providing the computational resources used in this study.

\bibliography{aaai2027}

@InProceedings{rdface2026,
        title     = {RDFace: A Benchmark Dataset for Rare Disease Facial Image Analysis under Extreme Data Scarcity and Phenotype-Aware Synthetic Generation},
        author    = {Ganlin Feng and Yuxi Long and Hafsa Ali and Erin Lou and Fahad Butt and Qian Liu and Yang Wang and Pingzhao Hu},
        booktitle = {Proceedings of the IEEE/CVF Conference on Computer Vision and Pattern Recognition (CVPR)},
        month     = {June},
        year      = {2026},
        pages     = {42976-42986}
}

@book{vovk2005,
  title     = {Algorithmic Learning in a Random World},
  author    = {Vovk, Vladimir and Gammerman, Alexander and Shafer, Glenn},
  year      = {2005},
  publisher = {Springer}
}

@article{lei2018,
  title   = {Distribution-Free Predictive Inference for Regression},
  author  = {Lei, Jing and G'Sell, Max and Rinaldo, Alessandro and Tibshirani, Ryan J. and Wasserman, Larry},
  journal = {Journal of the American Statistical Association},
  volume  = {113},
  number  = {523},
  pages   = {1094--1111},
  year    = {2018}
}

@article{angelopoulos2021intro,
  author = {Angelopoulos, Anastasios N. and Bates, Stephen},
  title = {Conformal Prediction: A Gentle Introduction},
  year = {2023},
  issue_date = {Mar 2023},
  publisher = {Now Publishers Inc.},
  address = {Hanover, MA, USA},
  volume = {16},
  number = {4},
  issn = {1935-8237},
  url = {https://doi.org/10.1561/2200000101},
  doi = {10.1561/2200000101},
  journal = {Found. Trends Mach. Learn.},
  month = mar,
  pages = {494–591},
  numpages = {114}
}

@inproceedings{romano2020aps,
author = {Romano, Yaniv and Sesia, Matteo and Cand\`{e}s, Emmanuel J.},
title = {Classification with valid and adaptive coverage},
year = {2020},
isbn = {9781713829546},
publisher = {Curran Associates Inc.},
address = {Red Hook, NY, USA},
booktitle = {Proceedings of the 34th International Conference on Neural Information Processing Systems},
articleno = {302},
numpages = {11},
location = {Vancouver, BC, Canada},
series = {NIPS '20}
}

@inproceedings{angelopoulos2021raps,
  title={Uncertainty Sets for Image Classifiers using Conformal Prediction},
  author={Anastasios Nikolas Angelopoulos and Stephen Bates and Michael Jordan and Jitendra Malik},
  booktitle={International Conference on Learning Representations},
  year={2021},
  url={https://openreview.net/forum?id=eNdiU_DbM9}
}

@inproceedings{ding2023clustered,
  title     = {Class-Conditional Conformal Prediction with Many Classes},
  author    = {Ding, Tiffany and Angelopoulos, Anastasios N. and Bates, Stephen and Jordan, Michael I. and Tibshirani, Ryan J.},
  booktitle = {Advances in Neural Information Processing Systems},
  volume    = {36},
  year      = {2023}
}

@inproceedings{hjort2024clustered,
  title     = {Clustered Conformal Prediction for the Housing Market},
  author    = {Hjort, Anders and Williams, Jonathan P. and Pensar, Johan},
  booktitle = {Proceedings of the Thirteenth Symposium on Conformal
               and Probabilistic Prediction with Applications},
  editor    = {Vantini, Simone and Fontana, Matteo and Solari, Aldo
               and Bostr{\"o}m, Henrik and Carlsson, Lars},
  series    = {Proceedings of Machine Learning Research},
  volume    = {230},
  pages     = {366--386},
  year      = {2024},
  publisher = {PMLR}
}

@inproceedings{gao2025sagcci,
  title     = {Bridging Fairness and Efficiency in Conformal Inference:
               A Surrogate-Assisted Group-Clustered Approach},
  author    = {Gao, Chenyin and Gilbert, Peter B. and Han, Larry},
  booktitle = {Proceedings of the 42nd International Conference
               on Machine Learning},
  editor    = {Singh, Aarti and Fazel, Maryam and Hsu, Daniel
               and Lacoste-Julien, Simon and Berkenkamp, Felix
               and Maharaj, Tegan and Wagstaff, Kiri and Zhu, Jerry},
  series    = {Proceedings of Machine Learning Research},
  volume    = {267},
  pages     = {18317--18336},
  year      = {2025},
  publisher = {PMLR}
}

@inproceedings{martinezgil2024homogeneous,
  title     = {Identifying Homogeneous and Interpretable Groups
               for Conformal Prediction},
  author    = {Martinez Gil, Natalia and Patel, Dhaval and Reddy, Chandra
               and Ganapavarapu, Giri and Vaculin, Roman
               and Kalagnanam, Jayant},
  booktitle = {Proceedings of the Fortieth Conference on
               Uncertainty in Artificial Intelligence},
  editor    = {Kiyavash, Negar and Mooij, Joris M.},
  series    = {Proceedings of Machine Learning Research},
  volume    = {244},
  pages     = {2471--2485},
  year      = {2024},
  publisher = {PMLR}
}

@inproceedings{plassier2025rectifying,
  title     = {Rectifying Conformity Scores for Better Conditional Coverage},
  author    = {Plassier, Vincent and Fishkov, Alexander and Dheur, Victor
               and Guizani, Mohsen and Ben Taieb, Souhaib
               and Panov, Maxim and Moulines, Eric},
  booktitle = {Proceedings of the 42nd International Conference
               on Machine Learning},
  editor    = {Singh, Aarti and Fazel, Maryam and Hsu, Daniel
               and Lacoste-Julien, Simon and Berkenkamp, Felix
               and Maharaj, Tegan and Wagstaff, Kiri and Zhu, Jerry},
  series    = {Proceedings of Machine Learning Research},
  volume    = {267},
  pages     = {49459--49492},
  year      = {2025},
  publisher = {PMLR}
}

@InProceedings{vovk2012conditional,
  title = 	 {Conditional Validity of Inductive Conformal Predictors},
  author = 	 {Vovk, Vladimir},
  booktitle = 	 {Proceedings of the Asian Conference on Machine Learning},
  pages = 	 {475--490},
  year = 	 {2012},
  editor = 	 {Hoi, Steven C. H. and Buntine, Wray},
  volume = 	 {25},
  series = 	 {Proceedings of Machine Learning Research},
  address = 	 {Singapore Management University, Singapore},
  month = 	 {04--06 Nov},
  publisher =    {PMLR},
  url = 	 {https://proceedings.mlr.press/v25/vovk12.html}
}

@article{Sadinle02012019,
  author = {Mauricio Sadinle and Jing Lei and Larry Wasserman},
  title = {Least Ambiguous Set-Valued Classifiers With Bounded Error Levels},
  journal = {Journal of the American Statistical Association},
  volume = {114},
  number = {525},
  pages = {223--234},
  year = {2019},
  publisher = {Taylor \& Francis},
  doi = {10.1080/01621459.2017.1395341},
}

@techreport{krizhevsky2009learning,
  title={Learning multiple layers of features from tiny images},
  author={Krizhevsky, Alex},
  year={2009},
  institution={University of Toronto}
}

@techreport{le2015tiny,
  title       = {Tiny {ImageNet} Visual Recognition Challenge},
  author      = {Le, Ya and Yang, Xuan},
  institution = {Stanford University},
  type        = {CS231n Project Report},
  year        = {2015},
}

@techreport{WahCUB_200_2011,
  Title = {The Caltech-UCSD Birds-200-2011 Dataset},
  Author = {Wah, C. and Branson, S. and Welinder, P. and Perona, P. and Belongie, S.},
  Year = {2011},
  Institution = {California Institute of Technology},
  Number = {CNS-TR-2011-001}
}

@inproceedings{nilsback2008automated,
  title={Automated flower classification over a large number of classes},
  author={Nilsback, Maria-Elena and Zisserman, Andrew},
  booktitle={2008 Sixth Indian Conference on Computer Vision, Graphics \& Image Processing},
  pages={722--729},
  year={2008},
  organization={IEEE}
}

@inproceedings{bossard14,
  title = {Food-101 -- Mining Discriminative Components with Random Forests},
  author = {Bossard, Lukas and Guillaumin, Matthieu and Van Gool, Luc},
  booktitle = {European Conference on Computer Vision},
  year = {2014}
}

@misc{li_andreeto_ranzato_perona_2022, 
  title={Caltech 101}, 
  DOI={10.22002/D1.20086}, 
  abstractNote={Pictures of objects belonging to 101 categories. About 40 to 800 images per category. Most categories have about 50 images. Collected in September 2003 by Fei-Fei Li, Marco Andreetto, and Marc'Aurelio Ranzato. The size of each image is roughly 300 x 200 pixels. We have carefully clicked outlines of each object in these pictures, these are included under the 'Annotations.tar'. There is also a MATLAB script to view the annotations, 'show_annotations.m'.}, 
  publisher={CaltechDATA}, 
  author={Li, Fei-Fei and Andreeto, Marco and Ranzato, Marc'Aurelio and Perona, Pietro}, 
  year={2022}, 
  month=apr, 
  language={eng} 
}

@article{shi2024conformal,
  title={Conformal prediction for class-wise coverage via augmented label rank calibration},
  author={Shi, Yuanjie and Ghosh, Subhankar and Belkhouja, Taha and Doppa, Janardhan R and Yan, Yan},
  journal={Advances in Neural Information Processing Systems},
  volume={37},
  pages={132133--132178},
  year={2024}
}

@inproceedings{ding2026conformal,
title={Conformal Prediction for Long-Tailed Classification},
author={Tiffany Ding and Jean-Baptiste Fermanian and Joseph Salmon},
booktitle={The Fourteenth International Conference on Learning Representations},
year={2026},
url={https://openreview.net/forum?id=8L83ZbFDjk}
}

@inproceedings{huang2017densenet,
  title={Densely Connected Convolutional Networks},
  author={Huang, Gao and Liu, Zhuang and Van Der Maaten, Laurens and Weinberger, Kilian Q.},
  booktitle={Proceedings of the IEEE Conference on Computer Vision and Pattern Recognition (CVPR)},
  pages={4700--4708},
  year={2017}
}

@InProceedings{pmlr-v70-guo17a,
  title = 	 {On Calibration of Modern Neural Networks},
  author =       {Chuan Guo and Geoff Pleiss and Yu Sun and Kilian Q. Weinberger},
  booktitle = 	 {Proceedings of the 34th International Conference on Machine Learning},
  pages = 	 {1321--1330},
  year = 	 {2017},
  editor = 	 {Precup, Doina and Teh, Yee Whye},
  volume = 	 {70},
  series = 	 {Proceedings of Machine Learning Research},
  month = 	 {06--11 Aug},
  publisher =    {PMLR},
  url = 	 {https://proceedings.mlr.press/v70/guo17a.html}
}

@inproceedings{10.1007/3-540-36755-1_29,
  author = {Papadopoulos, Harris and Proedrou, Kostas and Vovk, Volodya and Gammerman, Alex},
  title = {Inductive confidence machines for regression},
  year = {2002},
  isbn = {3540440364},
  publisher = {Springer-Verlag},
  address = {Berlin, Heidelberg},
  url = {https://doi.org/10.1007/3-540-36755-1_29},
  doi = {10.1007/3-540-36755-1_29},
  booktitle = {Proceedings of the 13th European Conference on Machine Learning},
  pages = {345–356},
  numpages = {12},
  location = {Helsinki, Finland},
  series = {ECML'02}
}

@article{papaioannou2026robust,
  title={Robust Conformal Prediction for Infrequent Classes},
  author={Jens-Michalis Papaioannou and Sebastian J{\"a}ger and Alexei Figueroa and David Stutz and Betty van Aken and Keno Bressem and Wolfgang Nejdl and Felix Gers and Alexander L{\"o}ser and Felix Biessmann},
  journal={Transactions on Machine Learning Research},
  issn={2835-8856},
  year={2026},
  url={https://openreview.net/forum?id=nJ4p8rh3Ig},
  note={}
}

@inproceedings{3327345.3327458,
  author = {Jiang, Heinrich and Kim, Been and Guan, Melody Y. and Gupta, Maya},
  title = {To trust or not to trust a classifier},
  year = {2018},
  publisher = {Curran Associates Inc.},
  address = {Red Hook, NY, USA},
  booktitle = {Proceedings of the 32nd International Conference on Neural Information Processing Systems},
  pages = {5546–5557},
  numpages = {12},
  location = {Montr\'{e}al, Canada},
  series = {NIPS'18}
}

@inproceedings{prototypical2017,
  author = {Snell, Jake and Swersky, Kevin and Zemel, Richard},
  title = {Prototypical networks for few-shot learning},
  year = {2017},
  isbn = {9781510860964},
  publisher = {Curran Associates Inc.},
  address = {Red Hook, NY, USA},
  booktitle = {Proceedings of the 31st International Conference on Neural Information Processing Systems},
  pages = {4080–4090},
  numpages = {11},
  location = {Long Beach, California, USA},
  series = {NIPS'17}
}

@inbook{NEURIPS2019_5103c358,
  author = {Romano, Yaniv and Patterson, Evan and Cand\`{e}s, Emmanuel J.},
  title = {Conformalized quantile regression},
  year = {2019},
  publisher = {Curran Associates Inc.},
  address = {Red Hook, NY, USA},
  booktitle = {Proceedings of the 33rd International Conference on Neural Information Processing Systems},
  articleno = {318},
  numpages = {11}
}

@article{barber2023conformal,
  title={Conformal prediction beyond exchangeability},
  author={Barber, Rina Foygel and Candes, Emmanuel J and Ramdas, Aaditya and Tibshirani, Ryan J},
  journal={The Annals of Statistics},
  volume={51},
  number={2},
  pages={816--845},
  year={2023},
  publisher={Institute of Mathematical Statistics}
}

@article{lin1991divergence,
  title={Divergence measures based on the Shannon entropy},
  author={Lin, Jianhua},
  journal={IEEE Transactions on Information Theory},
  volume={37},
  number={1},
  pages={145--151},
  year={1991}
}

@book{tsybakov2009nonparametric,
  title={Introduction to Nonparametric Estimation},
  author={Tsybakov, Alexandre B.},
  publisher={Springer},
  year={2009}
}

@book{villani2009optimal,
  title={Optimal Transport: Old and New},
  author={Villani, C{\'e}dric},
  volume={338},
  series={Grundlehren der mathematischen Wissenschaften},
  publisher={Springer},
  year={2009},
  doi={10.1007/978-3-540-71050-9}
}

\appendix
\onecolumn

\setcounter{section}{0}
\setcounter{subsection}{0}
\setcounter{figure}{0}
\setcounter{table}{0}
\setcounter{algorithm}{0}

\setcounter{secnumdepth}{2}
\renewcommand{\thesection}{\Alph{section}}
\renewcommand{\thesubsection}{\thesection.\arabic{subsection}}

\renewcommand{\thefigure}{\thesection.\arabic{figure}}
\renewcommand{\thetable}{\thesection.\arabic{table}}
\renewcommand{\thealgorithm}{\thesection.\arabic{algorithm}}

\makeatletter
\@addtoreset{figure}{section}
\@addtoreset{table}{section}
\makeatother

\newcommand{\manualtocline}[3]{%
  \noindent
  \makebox[1.6em][l]{#1}%
  #2\leaders\hbox{.\kern0.35em}\hfill
  \makebox[1.5em][r]{#3}\par
  \vspace{0.6em}
}

\begin{center}
{\LARGE\bfseries \method Supplementary Appendix}

\vspace{2em}

{\Large\bfseries Contents}
\end{center}

\vspace{2em}

\manualtocline{A}{Additional Method Details}{\pageref{app:method}}
\manualtocline{B}{Additional Experimental Details}{\pageref{app:experiments}}
\manualtocline{C}{Additional Experimental Results}{\pageref{app:full-results}}
\manualtocline{D}{Matched-Size and Matched-Coverage Analysis}{\pageref{app:matched}}
\manualtocline{E}{Structural Validation and Grouping Controls}{\pageref{app:structural-validation}}
\manualtocline{F}{Additional Ablation Results}{\pageref{app:additional_ablation}}
\manualtocline{G}{Uncertainty and Stability}{\pageref{app:stability}}
\manualtocline{H}{Real-World Case Study: RDFace}{\pageref{app:real_world}}
\manualtocline{I}{Limitations and Future Work}{\pageref{app:limitations}}
\manualtocline{J}{Reproducibility Checklist}{\pageref{app:reproducibility}}

\thispagestyle{empty}
\pagenumbering{arabic}
\pagestyle{plain}
\clearpage

\section{Additional Method Details}
\label{app:method}

\subsection{Overall Algorithm}
\label{app:overall-algorithm}

Algorithm~\ref{alg:sure-cp} summarizes the complete \method pipeline. The support set is used to construct the calibration-sharing partition, while the calibration set is used only after the partition has been fixed to estimate group-specific conformal thresholds.

\begin{algorithm}[ht]
\caption{\method}
\label{alg:sure-cp}
\begin{algorithmic}[1]
\Require
Support set $\mathcal{D}_{\mathrm{sup}}$,
calibration set $\mathcal{D}_{\mathrm{cal}}$,
label space $\mathcal{Y}=\{1,\ldots,K\}$,
fixed predictor with feature extractor $\phi$,
nonconformity score $s$,
significance level $\alpha$,
bootstrap replicates $R$,
and grouping parameters
$\tau,\gamma_u,\gamma_v,\rho$.

\Ensure
Calibration-sharing partition
$g:\mathcal{Y}\rightarrow\{1,\ldots,M\}$
and prediction set $C(x)$.

\State Extract normalized support features and compute class
prototypes $\{p_y\}_{y=1}^{K}$.

\For{$r=1,\ldots,R$}
    \State Construct Dirichlet-weighted bootstrap prototypes
    $\{\widetilde p_y^{(r)}\}_{y=1}^{K}$.
    \State Compute prototype affinities
    $A_{ij}^{\mathrm{proto},(r)}$.
    \State Compute prototype-induced confusion profiles
    $\widetilde h_y^{(r)}$ and confusion affinities
    $A_{ij}^{\mathrm{conf},(r)}$.
    \State Fuse the two components to obtain
    $A_{ij}^{(r)}$.
\EndFor

\State Compute the bootstrap mean affinity
$\overline A_{ij}$ and edge uncertainty $U_{ij}$.

\State Compute within-class instability $v_y$ and construct the
structural reliability affinity
$A_{ij}^{\mathrm{sure}}$.

\State Set
\[
L_{\rho,c}
=
\left\lceil
\frac{1/\rho-1}{c}
\right\rceil.
\]

\State Initialize the partition with singleton groups.

\While{$\min_{G\in\mathcal{P}}|G|<L_{\rho,c}$}
    \State Merge the eligible pair
    $(G_a^\star,G_b^\star)$ with the largest group affinity
    $B(G_a,G_b)$.
\EndWhile

\State Freeze the resulting partition
$\mathcal{P}=\{G_1,\ldots,G_M\}$ and define
$g(y)=m$ for $y\in G_m$.

\For{$m=1,\ldots,M$}
    \State Collect calibration scores
    \[
    \mathcal{S}_m
    =
    \left\{
    s(x_i,y_i):
    (x_i,y_i)\in\mathcal{D}_{\mathrm{cal}},
    \ g(y_i)=m
    \right\}.
    \]
    \State Compute the split-conformal threshold
    $\widehat q_{m,\alpha}$ from $\mathcal{S}_m$.
\EndFor

\State Return
\[
C(x)
=
\left\{
y\in\mathcal{Y}:
s(x,y)\leq
\widehat q_{g(y),\alpha}
\right\}.
\]

\end{algorithmic}
\end{algorithm}

\subsection{Bootstrap Structural Reliability Estimation}
\label{app:bootstrap-reliability}

The support set contains only a few examples from each class, so
a structural relationship inferred from a single empirical prototype
may be highly sensitive to individual support samples. \method
therefore uses Dirichlet-weighted bootstrap perturbations to assess
whether a pairwise relationship persists under plausible variations
of the available support evidence.

For class $y$, let
$\mathcal{Z}_y=\{z_{y,j}\}_{j=1}^{n_y^{\mathrm{sup}}}$.
At bootstrap replicate $r$, we draw
\[
\mathbf{w}^{(r)}_y
=
\left(
w^{(r)}_{y,1},\ldots,
w^{(r)}_{y,n_y^{\mathrm{sup}}}
\right)
\sim
\operatorname{Dirichlet}(\mathbf{1}).
\]

The sampled weights satisfy
\[
w_{y,j}^{(r)}\ge 0,
\qquad
\sum_{j=1}^{n_y^{\mathrm{sup}}}w_{y,j}^{(r)}=1,
\]
so each bootstrap prototype is a convex combination of all support
features from class $y$. The symmetric
$\operatorname{Dirichlet}(\mathbf{1})$ distribution treats all support
examples equally a priori, while different replicates continuously
perturb their relative contributions. Unlike conventional
with-replacement bootstrap sampling, this construction does not
discard support observations, which is particularly desirable when
$n_y^{\mathrm{sup}}$ is extremely small.

We then construct the normalized weighted prototype
\begin{equation}
\widetilde p_y^{(r)}
=
\frac{
\sum_{j=1}^{n_y^{\mathrm{sup}}}
w^{(r)}_{y,j}z_{y,j}
}{
\left\|
\sum_{j=1}^{n_y^{\mathrm{sup}}}
w^{(r)}_{y,j}z_{y,j}
\right\|_2
}.
\label{eq:app-bootstrap-prototype}
\end{equation}

For each pair of classes $(i,j)$, the bootstrap mean affinity is
\begin{equation}
\overline A_{ij}
=
\frac{1}{R}
\sum_{r=1}^{R}
A_{ij}^{(r)},
\label{eq:app-bootstrap-mean}
\end{equation}
and the corresponding bootstrap standard deviation is
\begin{equation}
U_{ij}
=
\sqrt{
\frac{1}{R-1}
\sum_{r=1}^{R}
\left(
A_{ij}^{(r)}
-
\overline A_{ij}
\right)^2
}.
\label{eq:app-bootstrap-uncertainty}
\end{equation}
The quantity $\overline A_{ij}$ represents the average structural
compatibility between classes $i$ and $j$, whereas $U_{ij}$ measures
the sensitivity of that relationship to perturbations of the scarce
support data. A large $U_{ij}$ indicates that the edge is not
consistently supported across bootstrap replicates and should
therefore receive less weight during calibration-sharing group
construction.

The bootstrap procedure is not used to estimate uncertainty in the
final conformal coverage guarantee. Instead, it quantifies the
stability of the support-derived structural graph before conformal
calibration begins.

\subsection{Structural Reliability Components}
\label{app:structural-components}

\method combines prototype geometry and prototype-induced confusion
because the two components characterize different aspects of
class-level model behavior.

The prototype component
\begin{equation}
A_{ij}^{\mathrm{proto},(r)}
=
\frac{
1+
\left\langle
\widetilde p_i^{(r)},
\widetilde p_j^{(r)}
\right\rangle
}{2}
\label{eq:app-prototype-affinity}
\end{equation}
measures direct geometric proximity between class representations.
Classes with similar prototypes occupy nearby regions of the learned
feature space and may therefore exhibit related prediction behavior.

Direct prototype similarity alone does not describe how each class is
positioned relative to all remaining classes. To capture this
higher-order structure, \method constructs the prototype-induced
confusion profile
\begin{equation}
\widetilde h_y^{(r)}
=
\operatorname{softmax}
\left(
\left[
\frac{
\left\langle
\widetilde p_y^{(r)},
\widetilde p_k^{(r)}
\right\rangle
}{\tau}
\right]_{k=1}^{K}
\right).
\label{eq:app-confusion-profile}
\end{equation}
Each entry of $\widetilde h_y^{(r)}$ reflects the relative structural
compatibility between class $y$ and one candidate class. Two classes
can therefore have similar confusion profiles even when their
prototype vectors are not the closest pair in the feature space.

For two probability vectors $p$ and $q$, the Jensen--Shannon
divergence is
\begin{equation}
\operatorname{JS}(p,q)
=
\frac{1}{2}
\operatorname{KL}(p\|m)
+
\frac{1}{2}
\operatorname{KL}(q\|m),
\qquad
m=\frac{p+q}{2},
\label{eq:app-js-definition}
\end{equation}
where $\operatorname{KL}$ denotes the Kullback--Leibler divergence.
Unlike the Kullback--Leibler divergence, the Jensen--Shannon
divergence is symmetric and bounded, making it suitable for comparing
two class-level confusion profiles.

We convert this divergence into an affinity through
\begin{equation}
A_{ij}^{\mathrm{conf},(r)}
=
1-
\frac{
\operatorname{JS}
\left(
\widetilde h_i^{(r)},
\widetilde h_j^{(r)}
\right)
}{\log 2}.
\label{eq:app-confusion-affinity}
\end{equation}
Because the Jensen--Shannon divergence is symmetric and lies in
$[0,\log 2]$ when natural logarithms are used, the normalized affinity
lies in $[0,1]$. A value close to one indicates that classes $i$ and
$j$ exhibit similar compatibility patterns over the full label space.

The two components are fused as
\begin{equation}
A_{ij}^{(r)}
=
\lambda_p
A_{ij}^{\mathrm{proto},(r)}
+
\lambda_c
A_{ij}^{\mathrm{conf},(r)},
\qquad
\lambda_p+\lambda_c=1.
\label{eq:app-affinity-fusion}
\end{equation}
Prototype affinity captures local geometric similarity, whereas
confusion affinity captures similarity in global structural
ambiguity. Their combination therefore avoids relying on either
pairwise distance or confusion structure alone.

\method further distinguishes structural affinity from structural
reliability. For class $y$, the within-class instability
\begin{equation}
v_y
=
\frac{1}{|\mathcal{Z}_y|}
\sum_{z\in\mathcal{Z}_y}
\left(
1-\langle z,p_y\rangle
\right)
\label{eq:app-within-class-instability}
\end{equation}
measures how tightly its support examples concentrate around the
class prototype. Large $v_y$ indicates that the empirical prototype
is a less coherent summary of the available support examples.

The final edge value is
\begin{equation}
A_{ij}^{\mathrm{sure}}
=
\operatorname{clip}
\left(
\overline A_{ij}
-
\gamma_u U_{ij}
-
\gamma_v\frac{v_i+v_j}{2},
0,1
\right),
\label{eq:app-sure-affinity}
\end{equation}
with $A_{ii}^{\mathrm{sure}}=1$. The edge-level term $U_{ij}$
penalizes relationships that vary across bootstrap replicates, while
the class-level term $(v_i+v_j)/2$ penalizes relationships involving
internally inconsistent classes. Consequently, two classes are
assigned a high structural reliability affinity only when they are
structurally compatible and that compatibility is supported by stable,
coherent support evidence.

\subsection{Calibration-Feasible Adaptive Group Construction}
\label{app:adaptive-grouping}

The support-derived affinity graph must satisfy two competing
requirements. Classes assigned to the same group should have high
structural reliability affinity, but each group must also contain
enough calibration examples to yield an adequately resolved empirical
conformal quantile.

Under the balanced protocol with $c$ calibration examples per class,
a group $G$ contains $c|G|$ calibration scores. Its attainable
quantile-grid resolution is
\begin{equation}
\Delta(G)
=
\frac{1}{c|G|+1}.
\label{eq:app-quantile-resolution}
\end{equation}
Given a maximum tolerated resolution $\rho$, requiring
$\Delta(G)\leq\rho$ gives
\begin{equation}
|G|
\geq
L_{\rho,c}
=
\left\lceil
\frac{1/\rho-1}{c}
\right\rceil.
\label{eq:app-min-group-size}
\end{equation}
For the main setting $c=2$ and $\rho=0.05$, this yields
$L_{\rho,c}=10$. For $\alpha \geq \rho$, this constraint also
ensures a finite threshold.

Let $\mathcal{P}$ denote the current partition. For two groups
$G_a,G_b\in\mathcal{P}$, their compatibility is
\begin{equation}
B(G_a,G_b)
=
\frac{1}{|G_a||G_b|}
\sum_{i\in G_a}
\sum_{j\in G_b}
A_{ij}^{\mathrm{sure}}.
\label{eq:app-group-compatibility}
\end{equation}
At each iteration, \method selects
\begin{equation}
(G_a^\star,G_b^\star)
=
\arg\max_{\substack{
G_a,G_b\in\mathcal{P},\;G_a\neq G_b\\
|G_a|<L_{\rho,c}\ \mathrm{or}\ |G_b|<L_{\rho,c}
}}
B(G_a,G_b).
\label{eq:app-greedy-pair}
\end{equation}
The selected pair is replaced by its union:
\begin{equation}
\mathcal{P}
\leftarrow
\left(
\mathcal{P}
\setminus
\{G_a^\star,G_b^\star\}
\right)
\cup
\{G_a^\star\cup G_b^\star\}.
\label{eq:app-group-update}
\end{equation}
Restricting eligible pairs to those containing at least one
under-sized group prevents unnecessary merging after both groups have
already achieved calibration feasibility. The procedure terminates
when
\begin{equation}
\min_{G\in\mathcal{P}}|G|
\geq
L_{\rho,c}.
\label{eq:app-group-termination}
\end{equation}

The resulting groups need not have identical sizes. Classes connected
by consistently strong structural reliability affinities may form
larger groups, while other classes are merged only as much as required
to satisfy the quantile-resolution constraint. This produces an
adaptive calibration-sharing structure rather than imposing a fixed
number of classes per group.

Importantly, the grouping procedure is completed before any
calibration score is computed. Once the partition is obtained, it is
frozen and reused across the evaluated nonconformity-score families.

\subsection{Theoretical Properties}
\label{app:theory}

\begin{proposition}
\label{prop:fixed-partition}

The calibration-sharing partition
\[
g:\mathcal{Y}\rightarrow\{1,\ldots,M\}
\]
constructed by \method depends only on the support set $\mathcal D_{\mathrm{sup}}$, the fixed predictor, and independent algorithmic randomness $\mathcal U$. 
Consequently, conditional on the support set and algorithmic randomness, the partition is fixed before conformal calibration begins.

\end{proposition}

\begin{proof}

The support-derived partition is constructed from normalized support features, bootstrap prototypes, prototype-induced confusion profiles, and the greedy grouping procedure described in Appendix~\ref{app:bootstrap-reliability}--\ref{app:adaptive-grouping}. Each of these quantities is computed solely from $\mathcal D_{\mathrm{sup}}$ and the fixed feature extractor. Calibration examples and their nonconformity scores are never used during group construction. Therefore,

\[
g
=
g(\mathcal D_{\mathrm{sup}}, \mathcal U),
\]

and the partition is fixed before any conformal threshold is
estimated.

\end{proof}

\begin{proposition}
\label{prop:conditional-validity}

Conditioned on the support set
$\mathcal D_{\mathrm{sup}}$, algorithmic randomness $\mathcal U$, and $g(Y_{n+1})=m$, suppose that the calibration examples assigned to group $m$ and the future test example are exchangeable with respect to their nonconformity scores. Then \method satisfies

\[
\Pr
\left(
Y_{n+1}\in C(X_{n+1})
\mid
g(Y_{n+1})=m,
\mathcal D_{\mathrm{sup}}, \mathcal U
\right)
\ge
1-\alpha
\]

for every group
$m=1,\ldots,M$.

\end{proposition}

\begin{proof}

By Proposition~\ref{prop:fixed-partition}, conditioning on
$\mathcal D_{\mathrm{sup}}$ and $\mathcal U$ fixes the partition
$g$ before conformal calibration.
Each group therefore applies the standard split conformal procedure
using only the calibration scores collected within that group.
Under the assumed exchangeability, the test nonconformity score has a uniform rank among the group-specific calibration and test scores after random tie-breaking. Without randomized tie-breaking, the use of an inclusive threshold yields conservative coverage. The standard split-conformal rank argument therefore gives

\[
\Pr
\left(
Y_{n+1}\in C(X_{n+1})
\mid
g(Y_{n+1})=m,
\mathcal D_{\mathrm{sup}}, \mathcal U
\right)
\ge
1-\alpha.
\]

Hence, \method satisfies finite-sample group-conditional split
conformal validity under the stated within-group exchangeability
assumption. This result does not imply class-conditional coverage.

It is important that the stated exchangeability condition is an
assumption of the proposition rather than a consequence of the
sampling protocol. In particular, using a fixed or balanced number
of calibration examples per class does not generally guarantee
within-group exchangeability when class-conditional score
distributions differ. Therefore, the empirical experiments should be
interpreted as evidence of coverage reliability under the evaluated
protocol, rather than as a direct validation of the theoretical
guarantee.

\end{proof}

\begin{proposition}
\label{prop:min-group-size}

Suppose each class contributes
$c$
calibration examples.
For any calibration-sharing group
$G$,
the empirical quantile resolution satisfies

\[
\Delta(G)
=
\frac{1}{c|G|+1}.
\]

Consequently, requiring
$\Delta(G)\le\rho$
is equivalent to

\[
|G|
\ge
L_{\rho,c}
=
\left\lceil
\frac{1/\rho-1}{c}
\right\rceil.
\]

\end{proposition}

\begin{proof}

Since every class contributes
$c$
calibration examples,
a group containing
$|G|$
classes has

\[
n_G
=
c|G|
\]

calibration scores.
The empirical split conformal quantile is therefore evaluated on a
grid with spacing

\[
\Delta(G)
=
\frac{1}{n_G+1}
=
\frac{1}{c|G|+1}.
\]

Requiring

\[
\Delta(G)
\le
\rho
\]

gives

\[
c|G|+1
\ge
\frac1\rho,
\]

which is equivalent to

\[
|G|
\ge
\frac{1/\rho-1}{c}.
\]

Since group size is an integer,

\[
L_{\rho,c}
=
\left\lceil
\frac{1/\rho-1}{c}
\right\rceil.
\]

\end{proof}

\clearpage

\section{Additional Experimental Details}
\label{app:experiments}

\subsection{Dataset and Splitting Details}
\label{app:datasets}

We evaluate \method on six balanced many-class image
classification benchmarks covering both generic object recognition and fine-grained visual recognition. 

CIFAR-100, TinyImageNet, Caltech-101, and Food-101 represent general object and scene recognition with substantial appearance diversity. CUB-200-2011 and Oxford Flowers-102 provide fine-grained recognition benchmarks characterized by high inter-class visual similarity, making reliable calibration particularly challenging. RDFace further evaluates \method on a real-world rare disease facial recognition benchmark with limited samples per class and clinically meaningful visual ambiguity. Together, these datasets assess the effectiveness of support-driven calibration sharing across diverse recognition scenarios.

For all datasets except RDFace, we sample 100 classes and follow the same balanced protocol described in Section~\ref{sec:experiment}. Each class contains $n_{\mathrm{sup}}=3$ support examples and $c=2$ calibration examples.

We use fixed 100-class subsets of the original Caltech-101,
Food-101, CUB-200-2011, and Oxford Flowers-102 datasets, and refer to them as Caltech-100, Food-100, CUB-100, and Flowers-100, respectively. 
TinyImageNet uses the official validation split after restricting the dataset to the selected 100 classes. Since Caltech-101 does not provide an official train/test split, we deterministically shuffle the images of each selected class using a fixed random seed ($\texttt{SPLIT\_SEED}=0$), use the first 30 images as the source pool for support and calibration sampling, and reserve the remaining images for testing.

\begin{table}[th]
\centering
\begin{tabular}{lcccccc}
\toprule
Dataset &
\# Classes &
\# Used Classes &
Domain &
\# Support/Class &
\# Calibration/Class &
\# Test Samples \\
\midrule
CIFAR-100          & 100 & 100 & Objects        & 3 & 2 & 10,000 \\
TinyImageNet       & 200 & 100 & Objects        & 3 & 2 & 5,000 \\
Caltech-100        & 101 & 100 & Objects        & 3 & 2 & 5,617 \\
Food-100           & 101 & 100 & Food           & 3 & 2 & 25,000 \\
CUB-100       & 200 & 100 & Birds          & 3 & 2 & 2,864 \\
Flowers-100 & 102 & 100 & Flowers        & 3 & 2 & 6,083 \\
RDFace             & 103  & 65  & Rare Diseases  & 3 & 1 & 65 \\
\bottomrule
\end{tabular}%
\caption{Summary of the evaluation datasets.}
\label{tab:dataset_summary}
\end{table}

\subsubsection{CIFAR-100}

CIFAR-100 contains 60,000 $32\times32$ natural images from 100
balanced object categories, with 600 images per class. It provides a
standard many-class recognition benchmark with substantial
intra-class variation. All images are resized to $224\times224$ for
the DenseNet-169 backbone.

\subsubsection{TinyImageNet-100}

TinyImageNet contains 200 object categories with 500 training and 50
validation images per class at $64\times64$ resolution. We use the
first 100 categories. Its greater background clutter, scale variation,
and appearance diversity provide a more challenging general
recognition setting than CIFAR-100.

\subsubsection{CUB-100}

CUB-100 consists of the first 100 bird species from CUB-200-2011.
It is a fine-grained recognition benchmark characterized by high
inter-class similarity and subtle discriminative visual attributes,
making it well suited for evaluating structurally informed calibration
sharing.

\subsubsection{Flowers-100}

Flowers-100 contains the first 100 categories from Oxford
Flowers-102. It provides a complementary fine-grained setting in
which visually related classes differ mainly in color, texture, and
petal shape.

\subsubsection{Food-100}

Food-100 is constructed from the first 100 categories of Food-101,
which contains 1,000 images per class. The dataset exhibits substantial
intra-class variation in viewpoint, illumination, presentation, and
background, providing a large-scale real-world recognition setting.

\subsubsection{Caltech-100}

Caltech-100 contains the first 100 object categories from
Caltech-101. Its semantically diverse classes and generally larger
inter-class separation provide a complementary general object
recognition benchmark.

\subsubsection{RDFace}

RDFace is a real-world pediatric rare disease facial recognition
benchmark with substantial inter-disease visual similarity and very
few images per class. RDFace-Real is available to qualified
researchers through a controlled-access procedure because the dataset
contains identifiable pediatric facial images. The access procedure
and dataset documentation are available from the RDFace project page
and repository.
We retain the 65 disease classes containing at least five images and
sample three support, one calibration, and one test example per class.
This setting evaluates conformal prediction under practical
many-class and extremely data-scarce conditions.

\subsection{Baseline Implementation Details}
\label{app:baseline_details}

\subsubsection{Standard CP}

Standard CP pools calibration examples from all classes and estimates
a single global conformal threshold. We use the identical
nonconformity scores (LAC, APS, or RAPS), backbone, support set,
calibration set, and test set as \method, differing only in the
threshold estimation strategy.

\subsubsection{Classwise CP}

Classwise CP estimates an independent conformal threshold for each
class using only the calibration examples from that class. Under our calibration protocol, each class contains only two
calibration examples, resulting in extremely coarse empirical
quantiles. We omit Classwise CP because it yields trivial prediction sets under this protocol.

\subsubsection{Clustered CP}

Clustered CP was originally proposed for
multi-class conformal prediction with sufficient calibration data and
requires an initial classwise calibration stage to estimate
class-specific thresholds before clustering. For our balanced many-class
benchmarks, each class contains only two calibration examples. Following the original procedure would
leave only a single calibration example per class for estimating
classwise thresholds, making the resulting clustering highly unstable.
To obtain a feasible baseline, we partition the two calibration
examples of each class into two disjoint subsets. One calibration
example is used to estimate the preliminary classwise thresholds for
class clustering, while the remaining calibration example is reserved
for the final conformal calibration within the resulting clusters.
This adaptation follows the original two-stage clustering pipeline but
uses the smallest possible disjoint calibration subsets permitted by
our calibration protocol.



\subsubsection{Random Matched (RandM)}

RandM constructs calibration-sharing groups by randomly assigning class labels while preserving exactly the same group-size multiset as \method. Consequently, RandM uses identical numbers of calibration examples per group and differs from \method only in the absence of support-driven structural grouping.

\subsubsection{Fuzzy-Q}
For Fuzzy-Q, we report two settings using the same backbone, data splits, and calibration protocol: the default setting \textit{Fuzzy-Q} with $\sigma=0.25$ and the additional setting \textit{Fuzzy-Q-0.05} with $\sigma=0.05$.

\paragraph{Interp-Q}
We use an adaptation of Interp-Q~\citep{ding2026conformal}
for extremely scarce calibration data, replacing infinite
classwise conformal thresholds with linearly interpolated
empirical quantiles. Class-specific thresholds are computed as
$q_y=(1-\tau)q_{\mathrm{global}}+\tau q_{\mathrm{linear},y}$,
with $\tau=0.25$ across all datasets and nonconformity scores.
We use the same backbone, data splits, and calibration budget
as \method. This adaptation does not retain exact finite-sample
conformal guarantees.


\section{Additional Experimental Results}
\label{app:full-results}

\subsection{Additional Dataset Results at $\alpha=0.10$}
\label{app:per-dataset}
Here we provide complete results for all six benchmark datasets,
including the two datasets not shown in the main table, Food-100 and
Caltech-100, in Table~\ref{tab:additional_results}. The results show that \method consistently achieves the best or second-best performance across all datasets, demonstrating its effectiveness in leveraging support-derived structural relationships for improved calibration sharing under extremely data-scarce regimes.

{\small
\begin{longtable}{llcccc}
\\

\toprule
Dataset & Method & Set Size &
Frac. Below Target $\downarrow$ &
Mean Undercoverage Gap $\downarrow$ &
Marginal Cov. \\
\midrule
\endfirsthead

\toprule
Dataset & Method & Set Size &
Frac. Below Target $\downarrow$ &
Mean Undercoverage Gap $\downarrow$ &
Marginal Cov. \\
\midrule
\endhead

CIFAR-100
& Standard
& 25.37
& 0.3258
& 0.0288
& 0.9071 \\
& Clustered CP
& 30.90
& 0.2908
& 0.0263
& 0.9167 \\
& Fuzzy-Q-0.05
& 26.89
& 0.5367
& 0.1225
& 0.8060 \\
& Fuzzy-Q
& 24.22
& 0.4317
& 0.0452
& 0.8840 \\
& Interp-Q 
& 16.64 
& 0.6867 
& 0.0886 
& 0.8244 \\
& RandM
& 29.59
& \underline{0.2843}
& \underline{0.0256}
& 0.9167 \\
& \textbf{\method}
& 32.40
& \textbf{0.2542}
& \textbf{0.0216}
& 0.9233 \\
\midrule
TinyImageNet-100
& Standard
& 24.77
& 0.3142
& 0.0289
& 0.9083 \\
& Clustered CP
& 31.43
& \textbf{0.2492}
& \underline{0.0241}
& 0.9229 \\
& Fuzzy-Q-0.05
& 24.34
& 0.5933
& 0.1429
& 0.7820 \\
& Fuzzy-Q
& 23.48
& 0.4217
& 0.0480
& 0.8811 \\
& Interp-Q 
& 16.65 
& 0.6367 
& 0.0881 
& 0.8262 \\
& RandM
& 29.20
& 0.2803
& 0.0265
& 0.9166 \\
& \textbf{\method}
& 28.76
& \underline{0.2658}
& \textbf{0.0236}
& 0.9191 \\
\midrule
CUB-100
& Standard
& 15.89
& 0.2733
& 0.0325
& 0.9146 \\
& Clustered CP
& 18.85
& 0.2808
& 0.0341
& 0.9157 \\
& Fuzzy-Q-0.05
& 17.55
& 0.5417
& 0.1313
& 0.7983 \\
& Fuzzy-Q
& 14.98
& 0.3542
& 0.0393
& 0.8992 \\
& Interp-Q 
& 11.26 
& 0.5408 
& 0.0713 
& 0.8504 \\
& RandM
& 18.39
& \underline{0.2409}
& \underline{0.0283}
& 0.9239 \\
& \textbf{\method}
& 19.53
& \textbf{0.2250}
& \textbf{0.0232}
& 0.9312 \\
\midrule
Flowers-100
& Standard
& 21.91
& 0.2775
& 0.0450
& 0.9102 \\
& Clustered CP
& 22.28
& \underline{0.2433}
& \underline{0.0315}
& 0.9208 \\
& Fuzzy-Q-0.05
& 17.87
& 0.5542
& 0.1334
& 0.7889 \\
& Fuzzy-Q
& 20.40
& 0.3233
& 0.0466
& 0.8973 \\
& Interp-Q 
& 14.01 
& 0.5408 
& 0.0875 
& 0.8334 \\
& RandM
& 22.59
& 0.2520
& 0.0402
& 0.9164 \\
& \textbf{\method}
& 22.95
& \textbf{0.2333}
& \textbf{0.0307}
& 0.9294 \\
\midrule
Food-100
& Standard
& 44.80
& 0.2692
& 0.0214
& 0.9209 \\
& Clustered CP
& 49.78
& \textbf{0.2375}
& \underline{0.0201}
& 0.9290 \\
& Fuzzy-Q-0.05
& 35.95
& 0.5383
& 0.1200
& 0.8077 \\
& Fuzzy-Q
& 39.21
& 0.4250
& 0.0465
& 0.8854 \\
& Interp-Q 
& 31.70 
& 0.5742 
& 0.0678 
& 0.8519 \\
& RandM
& 47.50
& 0.2519
& 0.0208
& 0.9256 \\
& \textbf{\method}
& 48.34
& \underline{0.2483}
& \textbf{0.0180}
& 0.9293 \\
\midrule
Caltech-100
& Standard
& 15.26
& 0.3317
& 0.0588
& 0.8556 \\
& Clustered CP
& 16.04
& 0.2992
& 0.0447
& 0.8902 \\
& Fuzzy-Q-0.05
& 14.39
& 0.5533
& 0.1438
& 0.7978 \\
& Fuzzy-Q
& 15.11
& 0.3833
& 0.0618
& 0.8618 \\
& Interp-Q 
& 9.74 
& 0.5425 
& 0.1039 
& 0.7940 \\
& RandM
& 17.38
& \underline{0.2700}
& \underline{0.0441}
& 0.8844 \\
& \textbf{\method}
& 17.63
& \textbf{0.2692}
& \textbf{0.0412}
& 0.8979 \\
\bottomrule
\caption{Averaged benchmark results at $\alpha=0.10$, averaged over LAC, APS, and RAPS. We report two Fuzzy-Q settings: \textit{Fuzzy-Q} ($\sigma=0.25$) and \textit{Fuzzy-Q-0.05} ($\sigma=0.05$). \textbf{Bold} and underlined values denote the best and second-best values for the two reliability-error metrics within each dataset.}
\label{tab:additional_results}
\end{longtable}
}

\paragraph{Comparison with Interp-Q.}
Interp-Q produces smaller prediction sets across all six datasets but consistently falls below the nominal marginal coverage target. In contrast, \method achieves lower FracBelow and MeanGap across all benchmarks, with higher empirical marginal coverage. These results highlight the different coverage--efficiency trade-offs of quantile adaptation and support-driven calibration sharing under extreme calibration scarcity.

\subsection{Additional Reliability--Efficiency Trade-offs and Marginal Coverage Sensitivity Analysis}

\begin{figure*}[h]
    \centering

    \begin{subfigure}[t]{0.49\textwidth}
        \centering
        \includegraphics[width=\linewidth]{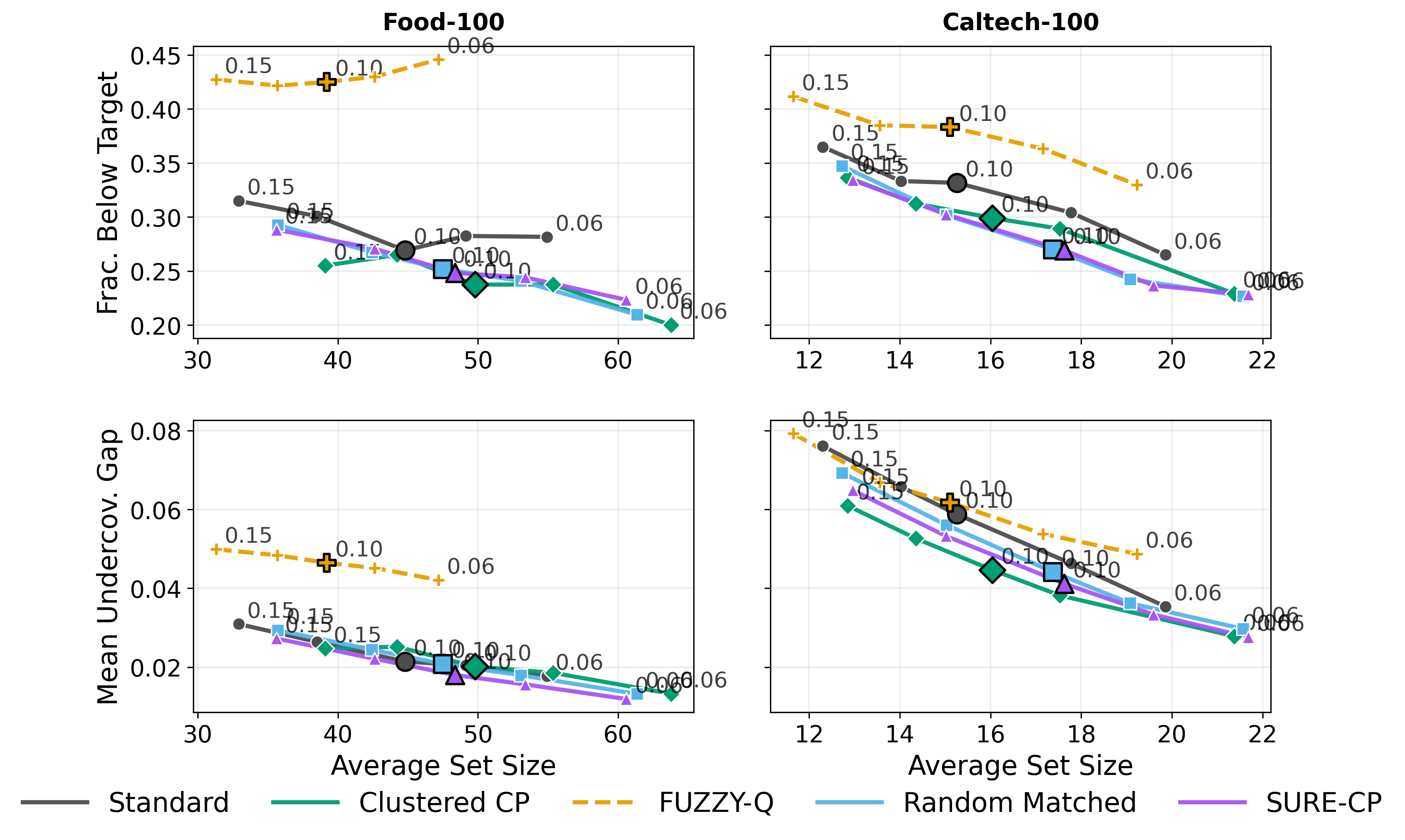}
        \caption{Reliability--efficiency trade-off.}
        \label{fig:left_figure}
    \end{subfigure}
    \hfill
    \begin{subfigure}[t]{0.49\textwidth}
        \centering
        \includegraphics[width=\linewidth]{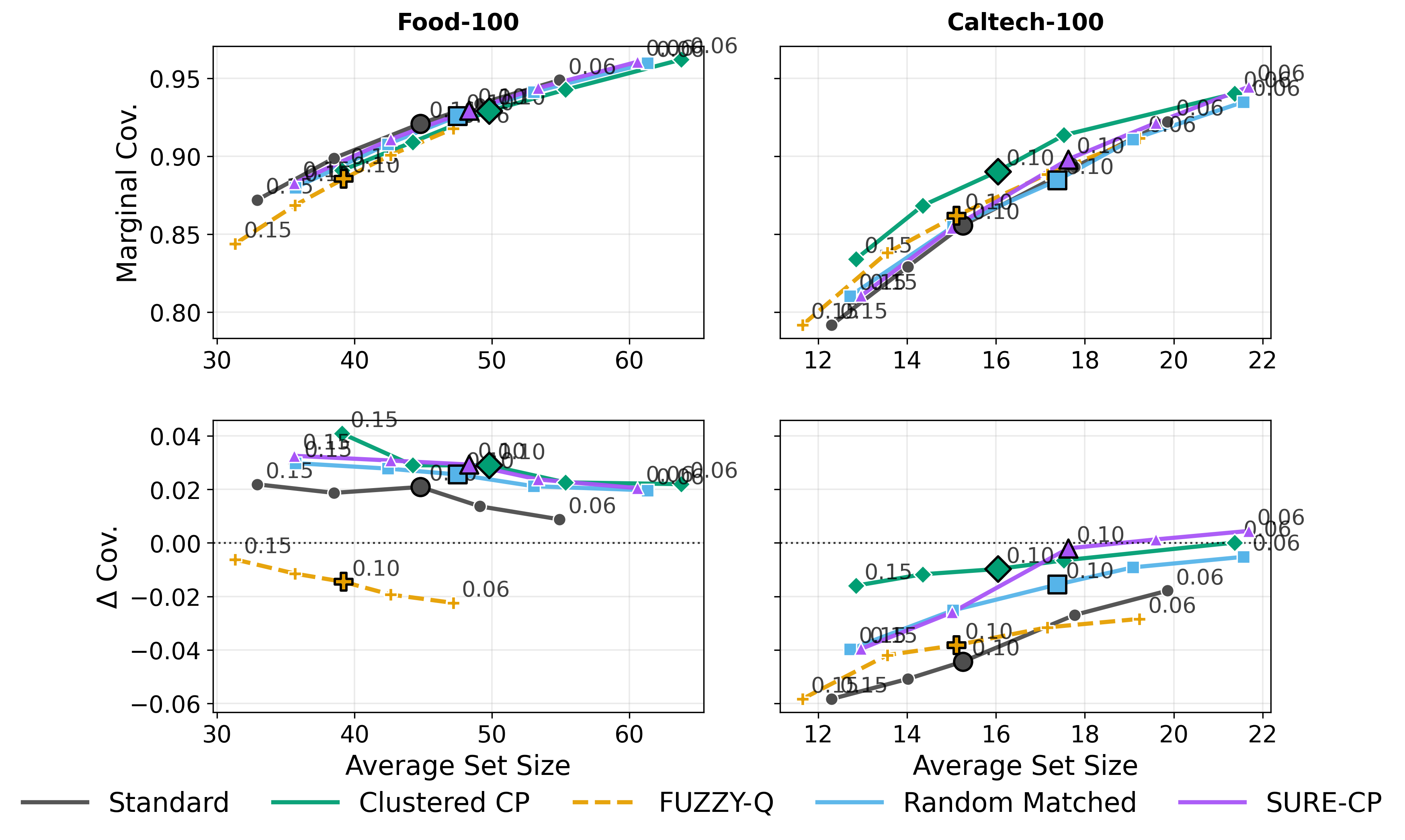}
        \caption{Marginal coverage sensitivity analysis.}
        \label{fig:right_figure}
    \end{subfigure}

    \caption{Additional reliability--efficiency trade-offs and marginal coverage sensitivity on Food-100 and Caltech-100.}
    \label{fig:two_figures}
\end{figure*}

In this section, we provide the additional reliability--efficiency trade-offs and marginal coverage sensitivity analysis for the additional dataset Food-100 and Caltech-100 in Figure~\ref{fig:left_figure} and Figure~\ref{fig:right_figure}. The results show that SURE-CP consistently improves lower-tail reliability relative to pooled CP, with modest but consistent gains over RandM.

\subsection{Per-Score Results at $\alpha=0.10$}
\label{app:per-score}
We additionally report the results on all 6 datasets by each nonconformity score (LAC, APS, and RAPS) in Table~\ref{tab:per_score_results}. The results show that \method achieves the most consistent performance across all nonconformity scores.

{\small
\begin{longtable}{lllcccc}
\toprule
Dataset & Score & Method & Set Size & Frac. Below Target $\downarrow$ & Mean Undercoverage Gap $\downarrow$ & Marginal Cov. \\
\midrule
\endfirsthead
\toprule
Dataset & Score & Method & Set Size & Frac. Below Target $\downarrow$ & Mean Undercoverage Gap $\downarrow$ & Marginal Cov. \\
\midrule
\endhead
CIFAR-100 & LAC & Standard & 21.57 & 0.3100 & 0.0282 & 0.9095 \\
 &  & Clustered CP & 28.05 & \textbf{0.2275} & \textbf{0.0186} & 0.9295 \\
 &  & Fuzzy-Q & 22.37 & 0.2825 & 0.0255 & 0.9132 \\
 &  & RandM & 25.13 & \underline{0.2728} & 0.0255 & 0.9182 \\
 &  & \method & 28.73 & \textbf{0.2275} & \underline{0.0192} & 0.9288 \\
\cmidrule(lr){2-7}
 & APS & Standard & 32.56 & 0.3350 & 0.0284 & 0.9025 \\
 &  & Clustered CP & 36.15 & 0.3575 & 0.0299 & 0.9059 \\
 &  & Fuzzy-Q & 29.75 & 0.4850 & 0.0417 & 0.8821 \\
 &  & RandM & 35.69 & \underline{0.3145} & \underline{0.0267} & 0.9104 \\
 &  & \method & 37.01 & \textbf{0.2900} & \textbf{0.0239} & 0.9145 \\
\cmidrule(lr){2-7}
 & RAPS & Standard & 21.99 & 0.3325 & 0.0299 & 0.9094 \\
 &  & Clustered CP & 28.51 & 0.2875 & 0.0304 & 0.9147 \\
 &  & Fuzzy-Q & 20.54 & 0.5275 & 0.0685 & 0.8568 \\
 &  & RandM & 27.95 & \underline{0.2657} & \underline{0.0247} & 0.9214 \\
 &  & \method & 31.46 & \textbf{0.2450} & \textbf{0.0217} & 0.9264 \\
\midrule
TinyImageNet-100 & LAC & Standard & 20.79 & 0.2900 & 0.0276 & 0.9115 \\
 &  & Clustered CP & 28.77 & \textbf{0.2100} & \textbf{0.0225} & 0.9271 \\
 &  & Fuzzy-Q & 21.66 & 0.2925 & 0.0254 & 0.9138 \\
 &  & RandM & 24.25 & 0.2681 & 0.0266 & 0.9174 \\
 &  & \method & 24.92 & \underline{0.2525} & \underline{0.0233} & 0.9227 \\
\cmidrule(lr){2-7}
 & APS & Standard & 32.34 & 0.3475 & 0.0293 & 0.9046 \\
 &  & Clustered CP & 37.85 & \textbf{0.2550} & \textbf{0.0221} & 0.9231 \\
 &  & Fuzzy-Q & 29.10 & 0.4300 & 0.0462 & 0.8801 \\
 &  & RandM & 36.06 & \underline{0.2949} & 0.0259 & 0.9149 \\
 &  & \method & 34.67 & 0.3075 & \underline{0.0257} & 0.9129 \\
\cmidrule(lr){2-7}
 & RAPS & Standard & 21.20 & 0.3050 & 0.0299 & 0.9087 \\
 &  & Clustered CP & 27.68 & 0.2825 & 0.0278 & 0.9185 \\
 &  & Fuzzy-Q & 19.69 & 0.5425 & 0.0726 & 0.8494 \\
 &  & RandM & 27.28 & \underline{0.2779} & \underline{0.0272} & 0.9175 \\
 &  & \method & 26.68 & \textbf{0.2375} & \textbf{0.0217} & 0.9217 \\
\midrule
CUB-100 & LAC & Standard & 10.60 & 0.2775 & 0.0339 & 0.9146 \\
 &  & Clustered CP & 12.92 & 0.2625 & 0.0331 & 0.9188 \\
 &  & Fuzzy-Q & 11.02 & 0.2650 & \underline{0.0291} & 0.9188 \\
 &  & RandM & 12.86 & \underline{0.2447} & 0.0296 & 0.9231 \\
 &  & \method & 14.88 & \textbf{0.2325} & \textbf{0.0257} & 0.9303 \\
\cmidrule(lr){2-7}
 & APS & Standard & 22.30 & 0.2800 & 0.0328 & 0.9117 \\
 &  & Clustered CP & 27.71 & \underline{0.2325} & \underline{0.0243} & 0.9295 \\
 &  & Fuzzy-Q & 20.32 & 0.3600 & 0.0397 & 0.8963 \\
 &  & RandM & 25.45 & 0.2405 & 0.0287 & 0.9217 \\
 &  & \method & 26.53 & \textbf{0.1975} & \textbf{0.0199} & 0.9344 \\
\cmidrule(lr){2-7}
 & RAPS & Standard & 14.77 & 0.2625 & 0.0307 & 0.9174 \\
 &  & Clustered CP & 15.93 & 0.3475 & 0.0451 & 0.8989 \\
 &  & Fuzzy-Q & 13.59 & 0.4375 & 0.0491 & 0.8825 \\
 &  & RandM & 16.84 & \textbf{0.2375} & \underline{0.0264} & 0.9269 \\
 &  & \method & 17.17 & \underline{0.2450} & \textbf{0.0239} & 0.9289 \\
\midrule
Flowers-100 & LAC & Standard & 2.07 & 0.3025 & 0.0448 & 0.8913 \\
 &  & Clustered CP & 4.10 & \textbf{0.2325} & \underline{0.0299} & 0.9144 \\
 &  & Fuzzy-Q & 2.84 & 0.4325 & 0.0690 & 0.8603 \\
 &  & RandM & 2.55 & 0.2773 & 0.0431 & 0.8955 \\
 &  & \method & 3.74 & \underline{0.2475} & \textbf{0.0271} & 0.9198 \\
\cmidrule(lr){2-7}
 & APS & Standard & 50.08 & 0.2525 & 0.0458 & 0.9252 \\
 &  & Clustered CP & 49.78 & \textbf{0.2225} & \textbf{0.0304} & 0.9310 \\
 &  & Fuzzy-Q & 45.32 & 0.2575 & 0.0355 & 0.9204 \\
 &  & RandM & 51.56 & 0.2339 & 0.0406 & 0.9308 \\
 &  & \method & 51.55 & \underline{0.2250} & \underline{0.0339} & 0.9385 \\
\cmidrule(lr){2-7}
 & RAPS & Standard & 13.58 & 0.2775 & 0.0445 & 0.9141 \\
 &  & Clustered CP & 12.95 & 0.2750 & \underline{0.0343} & 0.9171 \\
 &  & Fuzzy-Q & 13.05 & 0.2800 & 0.0352 & 0.9112 \\
 &  & RandM & 13.66 & \underline{0.2449} & 0.0370 & 0.9228 \\
 &  & \method & 13.57 & \textbf{0.2275} & \textbf{0.0310} & 0.9298 \\
\midrule
Food-100 & LAC & Standard & 41.09 & 0.2725 & 0.0213 & 0.9204 \\
 &  & Clustered CP & 47.39 & \textbf{0.1950} & \textbf{0.0164} & 0.9344 \\
 &  & Fuzzy-Q & 44.08 & \underline{0.2250} & \underline{0.0168} & 0.9295 \\
 &  & RandM & 44.90 & 0.2386 & 0.0194 & 0.9282 \\
 &  & \method & 45.11 & 0.2350 & 0.0170 & 0.9307 \\
\cmidrule(lr){2-7}
 & APS & Standard & 47.69 & \textbf{0.2750} & \textbf{0.0209} & 0.9185\\
 &  & Clustered CP & 49.78 & 0.3250 & 0.0289 & 0.9134 \\
 &  & Fuzzy-Q & 40.53 & 0.4750 & 0.0445 & 0.8812 \\
 &  & RandM & 49.12 & \underline{0.2754} & 0.0225 & 0.9192 \\
 &  & \method & 49.36 & 0.3050 & \underline{0.0219} & 0.9189 \\
\cmidrule(lr){2-7}
 & RAPS & Standard & 45.62 & 0.2600 & 0.0220 & 0.9238 \\
 &  & Clustered CP & 52.17 & \textbf{0.1925} & \textbf{0.0151} & 0.9391 \\
 &  & Fuzzy-Q & 33.01 & 0.5750 & 0.0781 & 0.8456 \\
 &  & RandM & 48.50 & 0.2417 & 0.0206 & 0.9293 \\
 &  & \method & 50.55 & \underline{0.2050} & \textbf{0.0151} & 0.9382 \\
\midrule
Caltech-100 & LAC & Standard & 1.35 & 0.3350 & 0.0521 & 0.9329 \\
 &  & Clustered CP & 2.79 & \textbf{0.2775} & \underline{0.0389} & 0.9426 \\
 &  & Fuzzy-Q & 1.43 & 0.4950 & 0.0884 & 0.8707 \\
 &  & RandM & 1.46 & \underline{0.2925} & 0.0421 & 0.9408 \\
 &  & \method & 1.55 & 0.3000 & \textbf{0.0389} & 0.9410 \\
\cmidrule(lr){2-7}
 & APS & Standard & 35.27 & 0.3275 & 0.0632 & 0.8133 \\
 &  & Clustered CP & 36.45 & 0.3175 & \underline{0.0477} & 0.8572 \\
 &  & Fuzzy-Q & 34.97 & 0.3225 & 0.0483 & 0.8556 \\
 &  & RandM & 41.04 & \underline{0.2625} & 0.0481 & 0.8628 \\
 &  & \method & 41.60 & \textbf{0.2525} & \textbf{0.0434} & 0.8736 \\
\cmidrule(lr){2-7}
 & RAPS & Standard & 9.16 & 0.3325 & 0.0610 & 0.8206 \\
 &  & Clustered CP & 8.88 & \underline{0.3025} & 0.0473 & 0.8709 \\
 &  & Fuzzy-Q & 8.93 & 0.3325 & 0.0487 & 0.8590 \\
 &  & RandM & 9.63 & \textbf{0.2550} & \underline{0.0422} & 0.8497 \\
 &  & \method & 9.72 & \textbf{0.2550} & \textbf{0.0413} & 0.8792 \\
\bottomrule
\caption{Per-score main-method results at $\alpha=0.10$. \textbf{Bold} and \underline{underlined} values denote the best and second-best values for the two reliability-error metrics within each dataset.}
\label{tab:per_score_results}
\end{longtable}}

\subsection{Additional Backbone Results}
\label{app:additional-baselines}

\paragraph{Alternative backbone architectures.}
To examine whether the effectiveness of \method depends on a particular feature representation, we additionally evaluate ViT-B/16 and CLIP ViT-B/32. We extract the 768-dimensional post-LayerNorm class token from ViT-B/16 and the 512-dimensional post-projection visual embedding from CLIP ViT-B/32. All features are L2-normalized before constructing the structural reliability graph.

As shown in Table~\ref{tab:alternative_backbones}, \method achieves the lowest FracBelow and MeanGap across both backbones while maintaining comparable prediction-set sizes and higher marginal coverage than RandM and Clustered CP. These results suggest that the benefits of support-driven calibration sharing are not restricted to a specific backbone architecture.

\begin{table}[ht]
\centering
\small
\begin{tabular}{llcccc}
\toprule
Backbone & Method & Set Size & Frac. Below Target $\downarrow$
& Mean Undercoverage Gap $\downarrow$ & Marginal Cov. \\
\midrule
ViT-B/16
& RandM        & 12.69  & 0.2920 & 0.0260 & 0.9168 \\
& Clustered CP & 11.53 & 0.3525 & 0.0321 & 0.9053 \\
& \method      & 12.24 & \textbf{0.2900} & \textbf{0.0218} & 0.9197 \\
\midrule
CLIP ViT-B/32
& RandM        & 15.19 & 0.3251 & 0.0337 & 0.9078 \\
& Clustered CP & 17.42 & 0.3225 & 0.0387 & 0.9049 \\
& \method      & 15.36 & \textbf{0.2950} & \textbf{0.0290} & 0.9125 \\
\bottomrule
\end{tabular}
\caption{Alternative backbone results on CIFAR-100 using the LAC score at $\alpha=0.10$.}
\label{tab:alternative_backbones}
\end{table}

\section{Matched-Size and Matched-Coverage Analysis}
\label{app:matched}

Comparisons at the same nominal $\alpha$ may be confounded by differences in empirical marginal coverage and prediction-set size. We therefore conduct two complementary analyses: matched set size and matched marginal coverage.

\subsection{Matched Set Size}

Table~\ref{tab:matched_size_sure} compares \method with competing methods at matched average prediction-set sizes. Across datasets, \method generally achieves lower class-level undercoverage than Standard CP and RandM, while maintaining comparable marginal coverage. Improvements over Clustered CP are more modest and vary across datasets and metrics. These results suggest that the observed reliability gains are not solely attributable to larger prediction sets.

\begin{table}[h]
\centering
\small
\setlength{\tabcolsep}{10pt}
\begin{tabular}{llccc}
\toprule
Dataset & Baseline & $\Delta$ FracBelow & $\Delta$ MeanGap & $\Delta$ Marginal Cov. \\
\midrule
CIFAR-100 & Standard & 0.0345 & 0.0017 & -0.0104 \\
 & Clustered CP & 0.0317 & 0.0036 & 0.0021 \\
 & Fuzzy-Q & 0.2382 & 0.0887 & 0.0885 \\
 & RandM & 0.0185 & 0.0018 & -0.0018 \\
\midrule
TinyImageNet-100 & Standard & 0.0157 & 0.0003 & -0.0098 \\
 & Clustered CP & -0.0128 & 0.0018 & 0.0046 \\
 & Fuzzy-Q & 0.2614 & 0.1065 & 0.1134 \\
 & RandM & 0.0080 & 0.0027 & 0.0038 \\
\midrule
CUB-100 & Standard & -0.0069 & 0.0021 & -0.0078 \\
 & Clustered CP & 0.0089 & 0.0054 & 0.0046 \\
 & Fuzzy-Q & 0.2726 & 0.1029 & 0.1166 \\
 & RandM & -0.0067 & 0.0031 & 0.0009 \\
\midrule
Flowers-100 & Standard & 0.0284 & 0.0075 & -0.0015 \\
 & Clustered CP & 0.0059 & -0.0017 & -0.0003 \\
 & Fuzzy-Q & 0.3433 & 0.1086 & 0.1300 \\
 & RandM & 0.0076 & 0.0052 & 0.0000 \\
\midrule
Food-100 & Standard & 0.0252 & -0.0001 & -0.0057 \\
 & Clustered CP & -0.0274 & 0.0006 & 0.0033 \\
 & Fuzzy-Q & 0.0682 & 0.0292 & 0.0315 \\
 & RandM & 0.0046 & 0.0021 & 0.0007 \\
\midrule
Caltech-100 & Standard & 0.0280 & 0.0058 & 0.0033 \\
 & Clustered CP & 0.0280 & -0.0051 & -0.0297 \\
 & Fuzzy-Q & 0.3089 & 0.1102 & 0.0959 \\
 & RandM & -0.0023 & 0.0003 & 0.0058 \\
\bottomrule
\end{tabular}
\caption{Matched-size comparison against \method at $\alpha=0.10$. Each entry averages over LAC, APS, and RAPS scores. $\Delta$ is signed so positive values favor \method; average set size is matched by construction, while marginal coverage is reported as an additional signed difference.}
\label{tab:matched_size_sure}
\end{table}

\subsection{Matched Marginal Coverage}
Table~\ref{tab:matched_coverage_sure} compares methods after matching marginal coverage, isolating prediction efficiency from coverage differences. At matched marginal coverage, \method generally reduces class-level undercoverage relative to Standard CP, although this can require larger prediction sets. Compared with Clustered CP and RandM, \method exhibits competitive coverage--efficiency trade-offs, with improvements varying across datasets. Together, these results support the effectiveness of support-driven calibration sharing beyond comparisons at a fixed nominal significance level.

\begin{table}[h]
\centering
\small
\setlength{\tabcolsep}{10pt}
\begin{tabular}{llccc}
\toprule
Dataset & Baseline & $\Delta$ Set Size & $\Delta$ FracBelow & $\Delta$ MeanGap \\
\midrule
CIFAR-100 & Standard & -2.6524 & 0.0478 & 0.0035 \\
 & Clustered CP & -0.2709 & 0.0277 & 0.0034 \\
 & Fuzzy-Q & 7.2913 & 0.0399 & 0.0165 \\
 & RandM & -0.8775 & 0.0206 & 0.0025 \\
\midrule
TinyImageNet-100 & Standard & -1.7257 & 0.0335 & 0.0029 \\
 & Clustered CP & 1.0632 & -0.0277 & -0.0005 \\
 & Fuzzy-Q & 11.0450 & 0.0354 & 0.0242 \\
 & RandM & 0.8672 & 0.0022 & 0.0019 \\
\midrule
CUB-100 & Standard & -0.8879 & 0.0054 & 0.0046 \\
 & Clustered CP & 0.5882 & 0.0028 & 0.0041 \\
 & Fuzzy-Q & 12.5209 & -0.0191 & 0.0209 \\
 & RandM & 0.1449 & -0.0087 & 0.0031 \\
\midrule
Flowers-100 & Standard & 0.4624 & 0.0256 & 0.0071 \\
 & Clustered CP & -0.1082 & 0.0068 & -0.0019 \\
 & Fuzzy-Q & 1.5737 & 0.0752 & 0.0152 \\
 & RandM & 0.3700 & 0.0035 & 0.0045 \\
\midrule
Food-100 & Standard & -1.6572 & 0.0315 & 0.0013 \\
 & Clustered CP & 1.9682 & -0.0014 & 0.0019 \\
 & Fuzzy-Q & 3.0858 & -0.0212 & 0.0005 \\
 & RandM & 0.1868 & 0.0000 & 0.0019 \\
\midrule
Caltech-100 & Standard & 0.5047 & 0.0356 & 0.0059 \\
 & Clustered CP & -0.8017 & 0.0288 & 0.0010 \\
 & Fuzzy-Q & -0.9441 & 0.2059 & 0.0660 \\
 & RandM & 0.3946 & -0.0093 & -0.0016 \\
\bottomrule
\end{tabular}
\caption{Matched-coverage comparison against \method at $\alpha=0.10$. Each entry averages over LAC, APS, and RAPS scores. $\Delta$ is signed so positive values favor \method; for set size, positive values indicate smaller prediction sets for \method at matched marginal coverage.}
\label{tab:matched_coverage_sure}
\end{table}

\subsection{Discussion}
Overall, the empirical results consistently support the effectiveness of \method across multiple evaluation protocols. In the standard setting, \method achieves improved class-level reliability while maintaining competitive prediction efficiency. The matched-size comparison further shows that these gains persist after controlling for prediction set size, indicating that they are not merely a consequence of producing larger prediction sets. Conversely, the matched-coverage comparison demonstrates that \method often attains comparable or better reliability without sacrificing prediction efficiency. Together, these results suggest that the proposed support-driven calibration-sharing strategy provides a more favorable balance between prediction efficiency and class-level reliability than existing calibration-sharing and adaptive calibration baselines.

\section{Structural Validation and Grouping Controls}
\label{app:structural-validation}

\subsection{Held-Out Structural Validation}
\label{app:heldout-validation}

To examine whether support-derived affinities reflect calibration behavior, we conduct an extended held-out analysis on CIFAR-100 using the LAC score.
To more thoroughly assess the robustness of the learned structural relationships under scarce support sampling, we conduct these analyses across ten random seeds (1,2,3,4,5,10,20,42,100,2026). 
Across 4,950 class pairs per seed, support-derived affinity exhibits a weak but consistently positive Spearman correlation with held-out score-distribution similarity, as shown in Table~\ref{tab:heldout_validation}. This result provides empirical support for the proposed structural affinity without implying within-group exchangeability or identical class-conditional score distributions.

\begin{table}[ht]
\centering
\small
\begin{tabular}{lc}
\toprule
Analysis & Result \\
\midrule
Spearman correlation & $0.142\pm0.028$ \\
Positive across seeds & $10/10$ \\
Aggregated $p$-value & $0.00098$ \\
Wasserstein-1 reduction vs. RandM & $8.03\%$ \\
Paired $p$-value & $0.0068$ \\
\bottomrule
\end{tabular}
\caption{Held-out validation of support-derived structural affinity on
CIFAR-100 using the LAC score.}
\label{tab:heldout_validation}
\end{table}

We additionally compare the within-group Wasserstein-1 distance of
held-out LAC score distributions. Relative to size-matched random
groups, the groups produced by \method reduce the within-group
Wasserstein-1 distance by $8.03\%$ under a paired comparison
($p=0.0068$), as reported in Table~\ref{tab:heldout_validation}. These results indicate that the learned groups contain more similar held-out score distributions than size-matched random groups.

To further assess threshold homogeneity, we compare within-group pairwise oracle class-threshold differences across grouping methods. We additionally include semantic superclass grouping, which partitions the 100 classes into 20 predefined superclasses.

\begin{table}[ht]
\centering
\small
\begin{tabular}{lc}
\toprule
Grouping method & Pairwise threshold difference \\
\midrule
Semantic Superclass   & $0.01344 \pm 0.00317$ \\
Clustered CP & $0.01301 \pm 0.00300$ \\
RandM        & $0.01453 \pm 0.00339$ \\
\method      & $\mathbf{0.01054} \pm 0.00235$ \\
\bottomrule
\end{tabular}
\caption{Mean pairwise oracle class-threshold differences on CIFAR-100.
Lower indicates more homogeneous thresholds.}
\label{tab:oracle_threshold}
\end{table}

As shown in Table~\ref{tab:oracle_threshold}, \method reduces within-group oracle threshold differences by 21.6\%, 19.0\%, and 27.5\% relative to superclass grouping, Clustered CP, and RandM, respectively. These results provide further empirical support for support-driven calibration sharing.

\subsection{Simpler Grouping and Equal-Budget Controls}
\label{app:grouping-controls}

To further examine the contribution of support-driven structural reliability, we compare \method with three alternative grouping strategies on CIFAR-100:

\begin{itemize}
    \item \textbf{Superclass grouping:}
    Uses the predefined semantic groups described above.

    \item \textbf{Support-based clustered grouping:}
    Constructs calibration-sharing groups using support data rather than calibration data, preserving all calibration examples for final threshold estimation.

    \item \textbf{Cosine-only grouping:}
    Constructs groups using prototype cosine similarity without confusion-profile affinity or structural reliability penalties.
\end{itemize}

All methods use identical support, calibration, and test splits, with two calibration examples per class available for final threshold estimation. We use the LAC score at $\alpha=0.1$.

\begin{table}[ht]
\centering
\small
\begin{tabular}{lcccc}
\toprule
Grouping Method
& Set Size
& Frac. Below Target $\downarrow$
& Mean Undercoverage Gap $\downarrow$
& Marginal Cov. \\
\midrule
Semantic Superclass
& 32.94 & 0.2575 & 0.0258 & 0.9245 \\
Support-based clustered grouping
& 26.41 & 0.2325 & 0.0222 & 0.9238 \\
Cosine-only grouping
& 25.12 & 0.2700 & 0.0253 & 0.9196 \\
\method
& 28.73 & \textbf{0.2275} & \textbf{0.0192} & 0.9288 \\
\bottomrule
\end{tabular}
\caption{Comparison with simpler grouping strategies under
identical calibration budgets on CIFAR-100 using the LAC
score at $\alpha=0.10$.}
\label{tab:grouping_controls}
\end{table}

As shown in Table~\ref{tab:grouping_controls},
\method achieves lower FracBelow and MeanGap than
all three alternative grouping strategies.
Compared with superclass grouping, \method improves
coverage reliability while producing smaller prediction
sets, suggesting that semantic relationships alone
are insufficient for calibration sharing.
The improvements over support-based clustered grouping
under an identical calibration budget indicate that
the gains are not solely attributable to preserving
calibration samples.
Compared with cosine-only grouping, the full structural
affinity design further reduces class-level
undercoverage, albeit with larger prediction sets.
Together, these results support the contribution of
support-driven structural grouping beyond semantic
or prototype similarity alone.

\section{Additional Ablation Results}
\label{app:additional_ablation}

\subsection{Component Ablation Across Datasets}
\label{app:ablation_tradeoff}

\begin{figure*}[ht]
    \centering

    \begin{subfigure}[t]{0.49\textwidth}
        \centering
        \includegraphics[width=\linewidth]{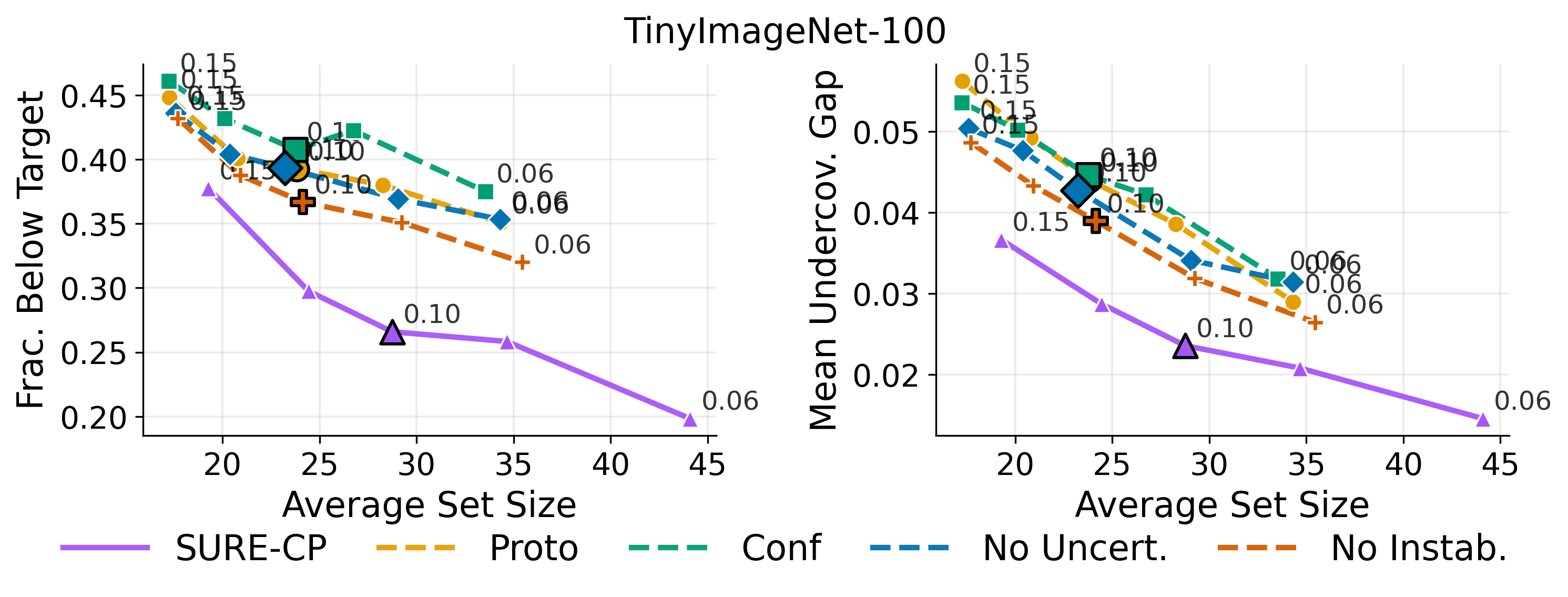}
    \end{subfigure}
    \hfill
    \begin{subfigure}[t]{0.49\textwidth}
        \centering
        \includegraphics[width=\linewidth]{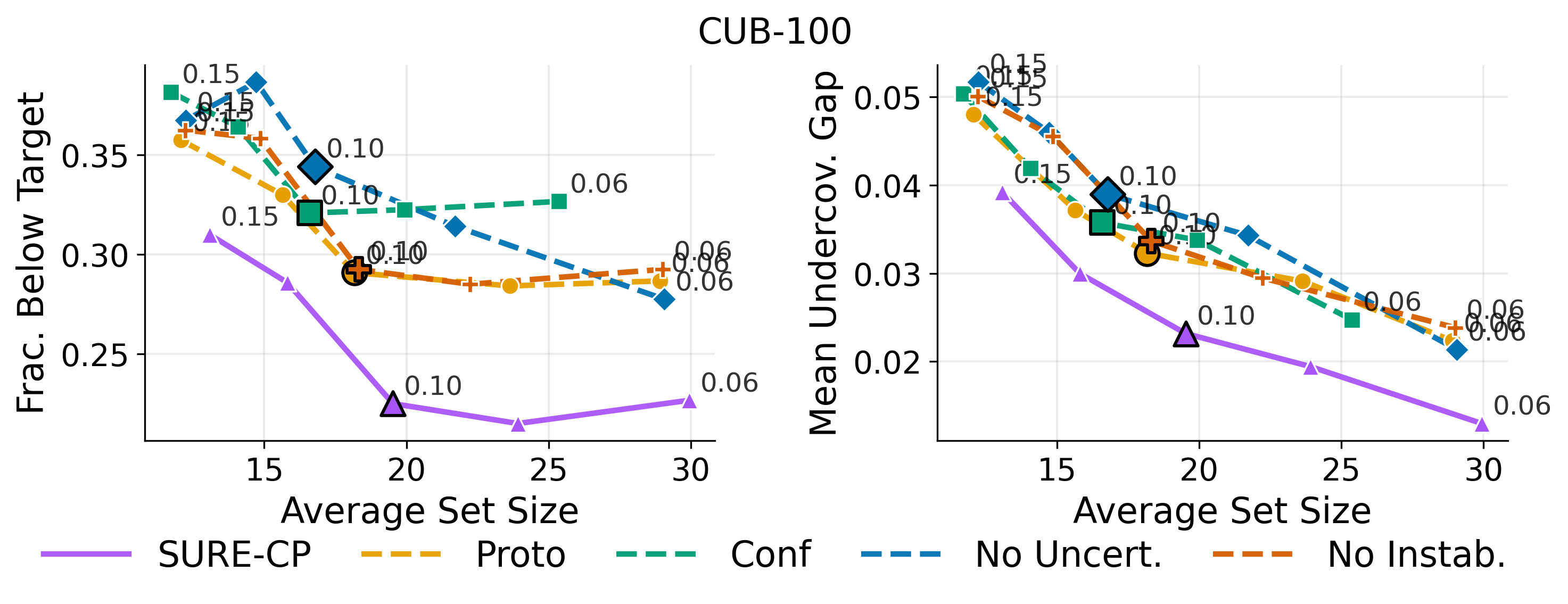}
    \end{subfigure}

    \vspace{0.5em}

    \begin{subfigure}[t]{0.49\textwidth}
        \centering
        \includegraphics[width=\linewidth]{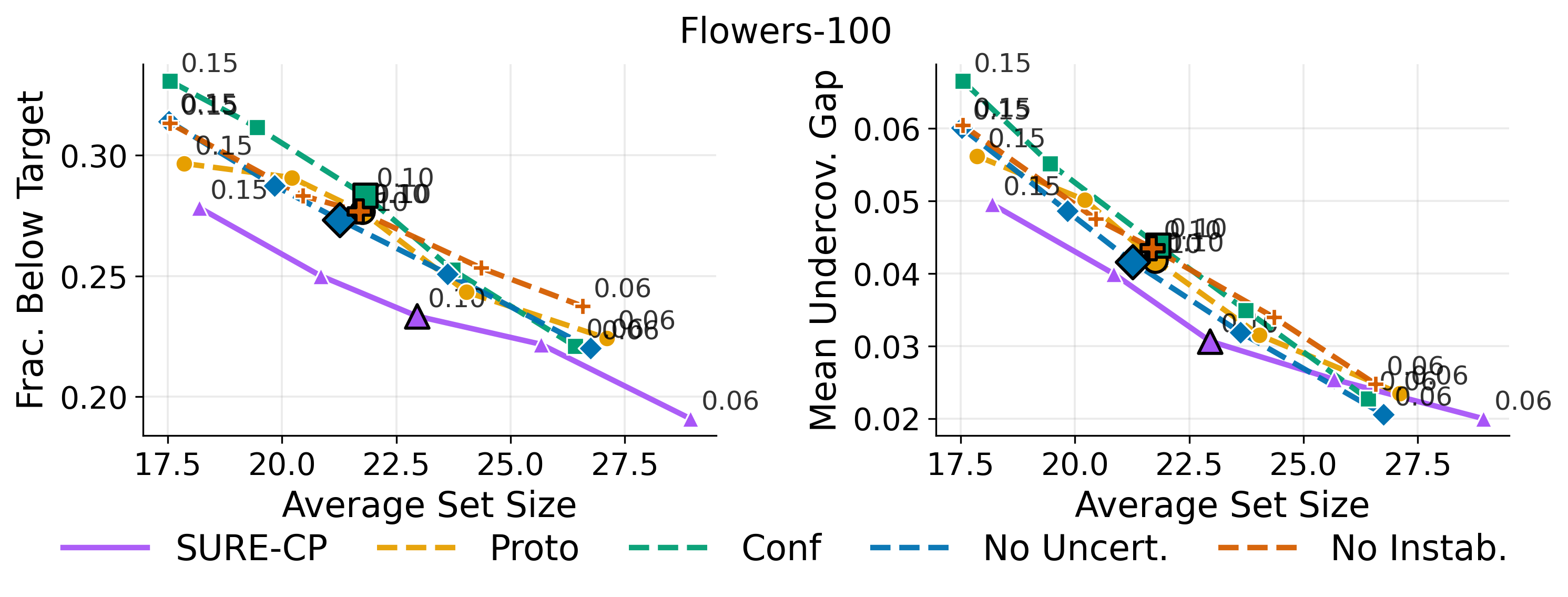}
    \end{subfigure}
    \hfill
    \begin{subfigure}[t]{0.49\textwidth}
        \centering
        \includegraphics[width=\linewidth]{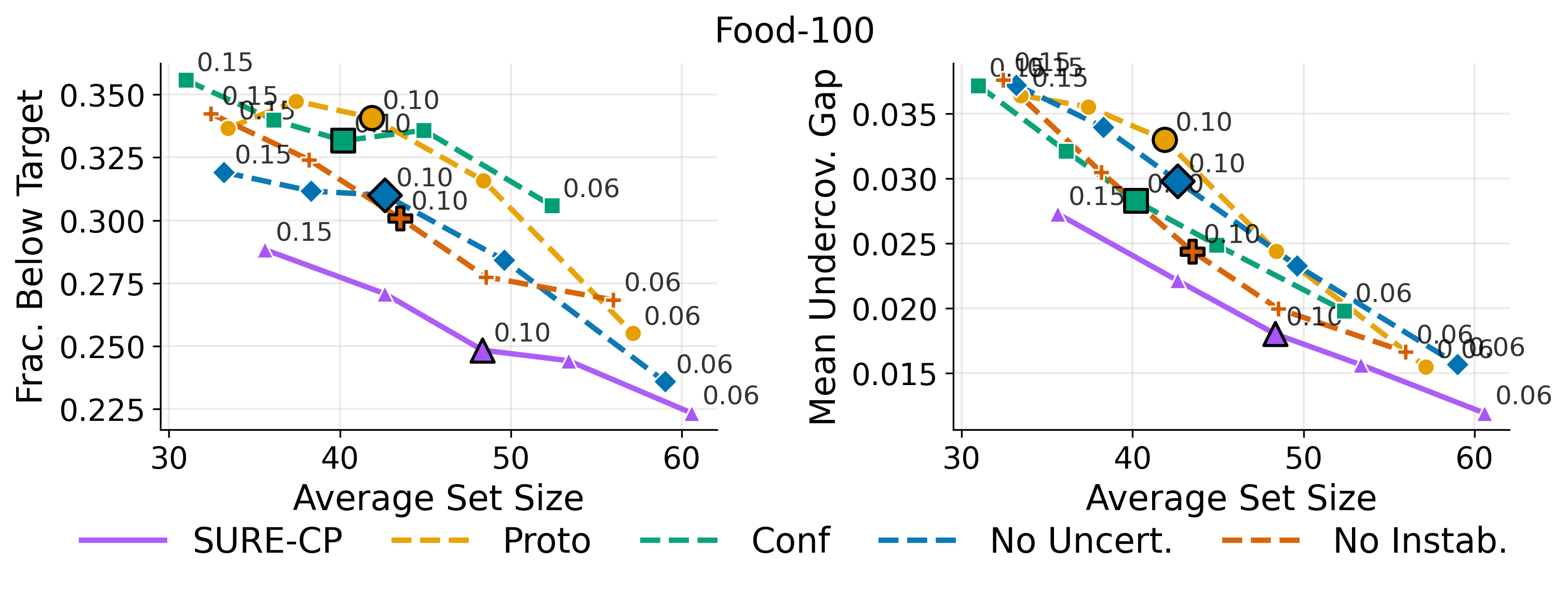}
    \end{subfigure}

    \vspace{0.5em}

    \begin{subfigure}[t]{0.49\textwidth}
        \centering
        \includegraphics[width=\linewidth]{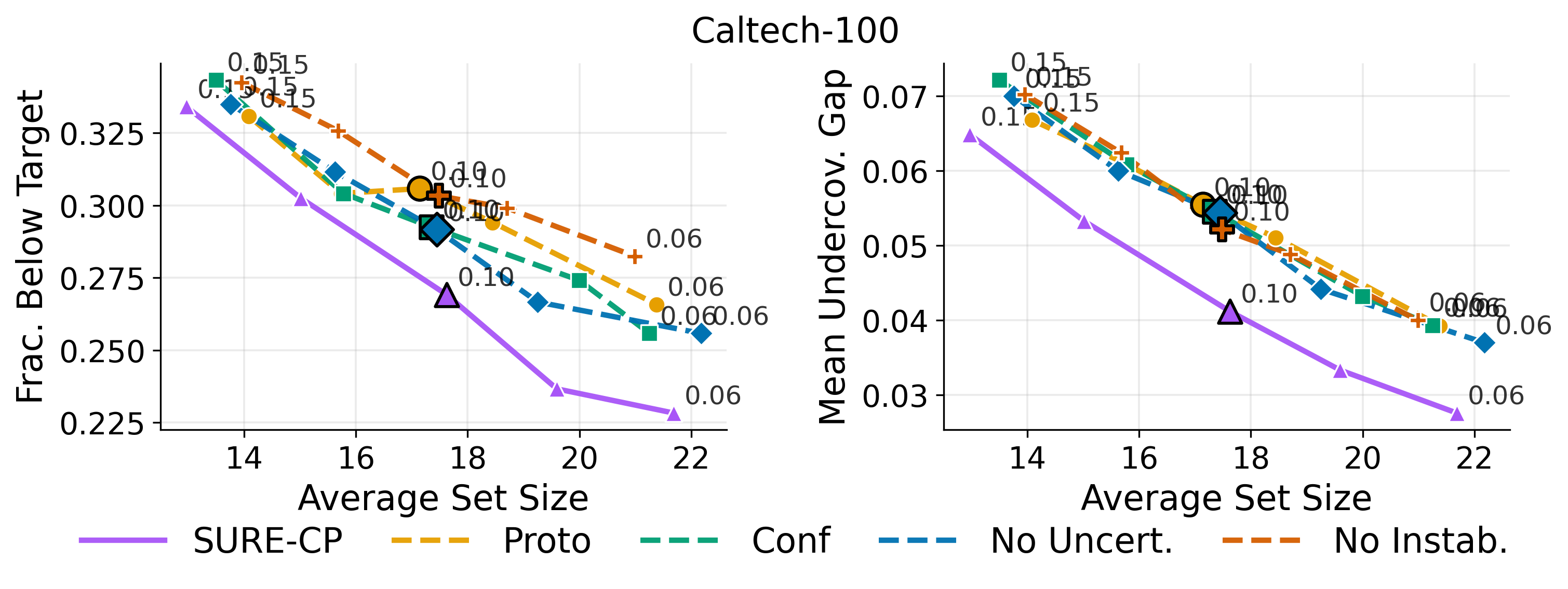}
    \end{subfigure}

    \caption{
    Trade-off analysis of \method and its ablated variants across five
    additional datasets.
    }
    \label{fig:ablation_tradeoff_all}
\end{figure*}

To complement the ablation study on CIFAR-100 presented in the main paper, we report the corresponding trade-off analyses on TinyImageNet-100, CUB-100, Flowers-100, Food-100, and Caltech-100 in Figure~\ref{fig:ablation_tradeoff_all}. Across all five datasets, \method consistently achieves a more favorable trade-off between prediction-set efficiency and class-level coverage reliability than its ablated variants. In particular, removing either the prototype affinity or confusion affinity generally shifts the trade-off curves away from the Pareto frontier, indicating that both structural cues contribute to reliable calibration sharing. Likewise, removing the reliability-aware uncertainty penalty consistently degrades the trade-off, demonstrating that uncertainty-aware structural reliability estimation provides complementary benefits beyond affinity estimation alone. These results show that the effectiveness of the proposed components generalizes across both general object recognition and fine-grained recognition benchmarks under extremely data-scarce regimes.

\subsection{Sensitivity to Distribution Distance Metrics}
\label{app:distance_sensitivity}
We evaluate the sensitivity of \method to the choice of distribution distance metric on CIFAR-100 at $\alpha=0.1$, comparing Jensen--Shannon (JS) divergence~\citep{lin1991divergence}, total variation (TV) distance~\citep{tsybakov2009nonparametric}, and Wasserstein distance~\citep{villani2009optimal}. 
As shown in Table~\ref{tab:distance_sensitivity}, JS reduces FracBelow by 17.1--17.3\% and MeanGap by 31.4--33.7\% relative to the alternative metrics, supporting its use as the default metric in \method.

\begin{table}[ht]
\centering
\small
\begin{tabular}{lcc}
\toprule
Distance Metric & Frac. Below Target $\downarrow$ & Mean Undercoverage Gap $\downarrow$ \\
\midrule
JS & \textbf{0.2542} $\pm$ 0.0438
   & \textbf{0.0216} $\pm$ 0.0043 \\
TV & 0.3067 $\pm$ 0.0625
   & 0.0326 $\pm$ 0.0038 \\
Wasserstein & 0.3075 $\pm$ 0.0452
            & 0.0315 $\pm$ 0.0043 \\
\bottomrule
\end{tabular}
\caption{Sensitivity to distribution distance metrics on CIFAR-100 at $\alpha=0.1$. Results are averaged across nonconformity scores within each seed and reported as mean $\pm$ SD across seeds.}
\label{tab:distance_sensitivity}
\end{table}

\section{Uncertainty and Stability}
\label{app:stability}

\subsection{Confidence Intervals Across Random Seeds}

To assess whether the reported improvements are robust to random support/calibration splits rather than driven by a single favorable seed, we report 95\% confidence intervals across four random seeds in Table~\ref{tab:alpha010_overall_ci}. For each seed, the metrics are first averaged over LAC, APS, and RAPS at $\alpha=0.10$, after which the mean and 95\% confidence interval are computed across seeds. The results show that \method generally remains among the best-performing methods across datasets for both FracBelow and MeanGap, with confidence intervals indicating stable performance across random splits.

{\scriptsize
\begin{longtable}{llcccc}
\toprule
Dataset & Method & Set Size &
Frac. Below Target $\downarrow$ &
Mean Undercoverage Gap $\downarrow$ &
Marginal Cov. \\
\midrule
\endfirsthead

\toprule
Dataset & Method & Set Size &
Frac. Below Target $\downarrow$ &
Mean Undercoverage Gap $\downarrow$ &
Marginal Cov. \\
\midrule
\endhead

CIFAR-100
& Standard
& 25.3706 [22.1372, 28.6040]
& 0.3258 [0.2685, 0.3832]
& 0.0288 [0.0235, 0.0341]
& 0.9071 [0.8989, 0.9154] \\

& Clustered CP
& 30.9046 [26.3814, 35.4278]
& 0.2908 [0.2040, 0.3776]
& 0.0263 [0.0171, 0.0355]
& 0.9167 [0.9015, 0.9319] \\

& Fuzzy-Q
& 24.2163 [21.8051, 26.6275]
& 0.4317 [0.3796, 0.4837]
& 0.0452 [0.0412, 0.0493]
& 0.8840 [0.8764, 0.8916] \\

& Random Matched
& 29.5895 [27.1472, 32.0317]
& \underline{0.2843 [0.2497, 0.3189]}
& \underline{0.0256 [0.0226, 0.0286]}
& 0.9167 [0.9109, 0.9224] \\

& \method
& 32.3996 [25.2800, 39.5192]
& \textbf{0.2542 [0.2112, 0.2971]}
& \textbf{0.0216 [0.0173, 0.0259]}
& 0.9233 [0.9142, 0.9323] \\

\midrule

TinyImageNet-100
& Standard
& 24.7742 [23.9420, 25.6064]
& 0.3142 [0.2741, 0.3542]
& 0.0289 [0.0243, 0.0336]
& 0.9083 [0.8996, 0.9170] \\

& Clustered CP
& 31.4343 [30.0041, 32.8645]
& \textbf{0.2492 [0.1894, 0.3089]}
& \underline{0.0241 [0.0155, 0.0327]}
& 0.9229 [0.9091, 0.9366] \\

& Fuzzy-Q
& 23.4818 [22.6403, 24.3234]
& 0.4217 [0.4027, 0.4406]
& 0.0480 [0.0434, 0.0527]
& 0.8811 [0.8747, 0.8875] \\

& Random Matched
& 29.1964 [28.3626, 30.0301]
& 0.2803 [0.2442, 0.3164]
& 0.0265 [0.0226, 0.0305]
& 0.9166 [0.9090, 0.9242] \\

& \method
& 28.7562 [26.8575, 30.6548]
& \underline{0.2658 [0.2182, 0.3135]}
& \textbf{0.0236 [0.0177, 0.0295]}
& 0.9191 [0.9081, 0.9302] \\

\midrule

CUB-100
& Standard
& 15.8890 [14.5603, 17.2177]
& 0.2733 [0.2352, 0.3114]
& 0.0325 [0.0274, 0.0376]
& 0.9146 [0.9037, 0.9255] \\

& Clustered CP
& 18.8537 [16.2629, 21.4445]
& 0.2808 [0.2109, 0.3508]
& 0.0341 [0.0260, 0.0423]
& 0.9157 [0.8976, 0.9338] \\

& Fuzzy-Q
& 14.9794 [13.5191, 16.4396]
& 0.3542 [0.3170, 0.3914]
& 0.0393 [0.0351, 0.0435]
& 0.8992 [0.8922, 0.9062] \\

& Random Matched
& 18.3851 [16.8810, 19.8892]
& \underline{0.2409 [0.2125, 0.2693]}
& \underline{0.0283 [0.0246, 0.0319]}
& 0.9239 [0.9157, 0.9322] \\

& \method
& 19.5257 [17.1361, 21.9154]
& \textbf{0.2250 [0.1942, 0.2558]}
& \textbf{0.0232 [0.0178, 0.0285]}
& 0.9312 [0.9241, 0.9382] \\

\midrule

Flowers-100
& Standard
& 21.9108 [21.2041, 22.6175]
& 0.2775 [0.2571, 0.2979]
& 0.0450 [0.0389, 0.0512]
& 0.9102 [0.9002, 0.9202] \\

& Clustered CP
& 22.2751 [20.4806, 24.0696]
& \underline{0.2433 [0.1906, 0.2961]}
& \underline{0.0315 [0.0232, 0.0399]}
& 0.9208 [0.8986, 0.9430] \\

& Fuzzy-Q
& 20.4038 [20.0787, 20.7290]
& 0.3233 [0.3022, 0.3445]
& 0.0466 [0.0412, 0.0519]
& 0.8973 [0.8887, 0.9058] \\

& Random Matched
& 22.5900 [22.2215, 22.9584]
& 0.2520 [0.2333, 0.2708]
& 0.0402 [0.0353, 0.0451]
& 0.9164 [0.9081, 0.9246] \\

& \method
& 22.9548 [21.7644, 24.1453]
& \textbf{0.2333 [0.2217, 0.2450]}
& \textbf{0.0307 [0.0286, 0.0327]}
& 0.9294 [0.9236, 0.9352] \\

\midrule

Food-100
& Standard
& 44.7996 [37.8164, 51.7829]
& 0.2692 [0.1697, 0.3686]
& 0.0214 [0.0126, 0.0302]
& 0.9209 [0.9022, 0.9396] \\

& Clustered CP
& 49.7800 [41.8681, 57.6919]
& \textbf{0.2375 [0.1726, 0.3024]}
& \underline{0.0201 [0.0117, 0.0286]}
& 0.9290 [0.9103, 0.9476] \\

& Fuzzy-Q
& 39.2066 [35.1260, 43.2872]
& 0.4250 [0.3651, 0.4849]
& 0.0465 [0.0410, 0.0519]
& 0.8854 [0.8748, 0.8961] \\

& Random Matched
& 47.5035 [41.1815, 53.8255]
& 0.2519 [0.1772, 0.3266]
& 0.0208 [0.0145, 0.0272]
& 0.9256 [0.9106, 0.9405] \\

& \method
& 48.3421 [41.5083, 55.1759]
& \underline{0.2483 [0.1513, 0.3454]}
& \textbf{0.0180 [0.0107, 0.0254]}
& 0.9293 [0.9115, 0.9470] \\

\midrule

Caltech-100
& Standard
& 15.2576 [14.4645, 16.0507]
& 0.3317 [0.2965, 0.3668]
& 0.0588 [0.0487, 0.0689]
& 0.8556 [0.8424, 0.8689] \\

& Clustered CP
& 16.0409 [14.6984, 17.3834]
& 0.2992 [0.2339, 0.3645]
& 0.0447 [0.0283, 0.0610]
& 0.8902 [0.8583, 0.9222] \\

& Fuzzy-Q
& 15.1089 [14.2776, 15.9402]
& 0.3833 [0.3405, 0.4262]
& 0.0618 [0.0499, 0.0737]
& 0.8618 [0.8469, 0.8767] \\

& Random Matched
& 17.3771 [15.7438, 19.0104]
& \underline{0.2700 [0.2183, 0.3217]}
& \underline{0.0441 [0.0358, 0.0525]}
& 0.8844 [0.8676, 0.9013] \\

& \method
& 17.6256 [16.3548, 18.8964]
& \textbf{0.2692 [0.2155, 0.3228]}
& \textbf{0.0412 [0.0339, 0.0485]}
& 0.8979 [0.8924, 0.9035] \\

\bottomrule
\caption{
Overall main-method results at $\alpha=0.10$, averaged over LAC, APS, and RAPS. Each entry reports the mean and 95\% CI across seeds.
}
\label{tab:alpha010_overall_ci}
\end{longtable}
}


\begin{table}[h]
\centering
\begin{tabular}{llccc}
\toprule
Baseline & Metric & Mean $\Delta$ & Median $\Delta$ & Wilcoxon $p$ \\
\midrule
Standard
& Frac. Below Target
& -0.0493 & -0.0433 & 3.018e-05 \\

Standard
& Mean Undercoverage Gap
& -0.0095 & -0.0082 & 2.384e-07 \\

Clustered CP
& Frac. Below Target
& -0.0175 & -0.0117 & 2.035e-01 \\

Clustered CP
& Mean Undercoverage Gap
& -0.0038 & -0.0009 & 1.280e-01 \\

Fuzzy-Q
& Frac. Below Target
& -0.1406 & -0.1333 & 1.192e-07 \\

Fuzzy-Q
& Mean Undercoverage Gap
& -0.0215 & -0.0222 & 1.192e-07 \\

RandM
& Frac. Below Target
& -0.0139 & -0.0084 & 3.399e-02 \\

RandM
& Mean Undercoverage Gap
& -0.0046 & -0.0042 & 2.015e-05 \\
\bottomrule
\end{tabular}
\caption{
Paired two-sided Wilcoxon signed-rank tests comparing \method with each baseline across random seeds. For each dataset and seed, metrics are first averaged over LAC, APS, and RAPS at $\alpha=0.10$. Mean $\Delta$ and median $\Delta$ denote paired differences (\method minus baseline), where negative values indicate better class-level reliability.
}
\label{tab:wilcoxon}
\end{table}

\subsection{Paired Statistical Tests}

To further assess whether these improvements are statistically significant, we perform paired two-sided Wilcoxon signed-rank tests using identical random support/calibration splits for all compared methods. For each dataset and random seed, the reported metrics are first averaged over LAC, APS, and RAPS, yielding paired observations for statistical comparison. Table~\ref{tab:wilcoxon} reports the resulting $p$-values for the two primary class-level reliability metrics. The results show that \method achieves statistically significant improvements over Standard CP, RandM, and Fuzzy-Q, while its improvements over the stronger Clustered CP baseline remain consistent but are not statistically significant.

\subsection{Two-Sided Coverage Gap}

The primary metrics in the main paper focus on undercoverage. To additionally account for overcoverage, we consider the two-sided coverage gap:
\begin{equation}
\mathrm{TwoSidedGap}
=
\frac{1}{K}\sum_{y=1}^{K}
\left|\widehat{\mathrm{Cov}}_y-(1-\alpha)\right|.
\end{equation}

As shown in Table~\ref{tab:two_sided_gap}, \method achieves the lowest overall two-sided coverage gap, reducing it by 2.9\% relative to Clustered CP and 3.8\% relative to both Standard CP and RandM. These results suggest that the improvements in class-level coverage reliability are not solely attributable to increasing coverage above the nominal target.

\begin{table}[ht]
\centering
\small
\begin{tabular}{lc}
\toprule
Method & TwoSidedGap $\downarrow$ \\
\midrule
Standard CP & 0.0813 \\
Clustered CP & 0.0805 \\
Fuzzy-Q & 0.0851 \\
RandM & 0.0813 \\
\method & \textbf{0.0782} \\
\bottomrule
\end{tabular}
\caption{Overall two-sided coverage gap at $\alpha=0.10$, averaged across six benchmark datasets and three nonconformity scores.}
\label{tab:two_sided_gap}
\end{table}

\section{Real-World Case Study: RDFace}
\label{app:real_world}

We present a real-world case study on the \textit{RDFace} dataset~\citep{rdface2026}, an extremely low-resource rare disease benchmark with substantial variation in class difficulty and representation. We retain 65 disease classes with five available images per class, allocating three support, one calibration, and one test example per class.

Since each class has only one test example, empirical classwise coverage is either zero or one. Consequently, $\mathrm{FracBelow}=1-\mathrm{MarginalCov}$ and $\mathrm{MeanGap}=(1-\alpha)(1-\mathrm{MarginalCov})$. These metrics do not provide independent evidence of class-level coverage balance.

\begin{table}[ht]
\centering
\small
\begin{tabular}{lcccc}
\toprule
Method & Set Size & FracBelow $\downarrow$ &
MeanGap $\downarrow$ & Marginal Cov. \\
\midrule
Standard CP & 55.31 & 0.1173 & 0.1056 & 0.8827 \\
Fuzzy-Q     & 50.82 & 0.1568 & 0.1411 & 0.8432 \\
RandM       & 58.89 & 0.0944 & 0.0849 & 0.9056 \\
\method     & 58.76 & \textbf{0.0768} &
\textbf{0.0691} & 0.9232 \\
\bottomrule
\end{tabular}
\caption{RDFace results at $\alpha=0.10$ under the
low-resource evaluation protocol.}
\label{tab:rdface_results}
\end{table}

\paragraph{Results and baseline interpretation.} As shown in Table~\ref{tab:rdface_results}, \method improves marginal coverage over Standard CP and RandM by 4.05 and 1.76 percentage points, respectively, with a comparable prediction-set size to RandM. Fuzzy-Q produces smaller prediction sets but exhibits substantial undercoverage and is omitted from Figure~7 for readability.

Our Clustered CP adaptation requires disjoint calibration subsets for group construction and threshold estimation, which is infeasible with one calibration example per class.

With one test example per class, FracBelow and MeanGap are deterministic transformations of empirical marginal coverage at a fixed significance level. We therefore interpret these results as a coverage–efficiency stress test rather than independent evidence of class-level reliability.

\section{Limitations and Future Work}
\label{app:limitations}

\subsection{Limitations}

Despite its consistent empirical performance, \method has several
limitations. First, the proposed calibration-sharing strategy relies
entirely on support-derived structural representations. Consequently,
its effectiveness depends on the quality of the learned feature space.
When support examples are extremely scarce, noisy, or fail to capture
the underlying class distribution, the estimated structural affinities
may become unreliable, leading to suboptimal calibration groups.

Second, \method constructs a single calibration-sharing structure prior
to conformal calibration and keeps it fixed throughout inference.
Although this design avoids using calibration labels to determine the
grouping and preserves the split-conformal protocol, it does not adapt
to distribution shifts or evolving class relationships. More flexible
calibration-sharing strategies may be beneficial when the underlying
data distribution changes over time.

Finally, our experiments focus on balanced many-class classification
under extremely data-scarce conditions. While the proposed framework generalizes
well across both general and fine-grained recognition benchmarks, its
behavior under more challenging settings, such as severe class
imbalance, open-set recognition, or continual learning, remains to be
investigated.

\subsection{Future Directions}

Several promising directions may further improve support-driven
calibration sharing. One direction is to develop richer structural
representations by incorporating multiple complementary sources of
support information, such as semantic relationships, feature
uncertainty, or learned class hierarchies, rather than relying solely
on feature-space similarities.

Another important direction is theoretical analysis. Although the
current work establishes the feasibility of support-driven calibration
sharing under the split-conformal framework, tighter theoretical
characterizations of grouping quality, robustness to support
uncertainty, and finite-sample behavior would provide a deeper
understanding of the proposed framework.

Finally, extending \method beyond balanced many-class classification is
an interesting avenue for future research. Potential applications
include long-tailed recognition, distribution-shift settings,
foundation-model representations, and other structured prediction
problems where calibration information is extremely limited but support
examples remain available.

\section{Reproducibility Checklist}
\label{app:reproducibility}

This section summarizes the implementation details required to reproduce our experiments, including the experimental protocol, hyperparameter settings, random seeds, and software configuration. Unless otherwise specified, all methods are evaluated under an identical experimental protocol. The same feature extractor, dataset splits, nonconformity-score families, and random seeds are shared
across all compared methods to ensure a fair comparison.

\subsection{Experimental Protocol}

\subsubsection{Backbone and Feature Extraction}

We adopt a DenseNet-169 backbone pretrained on ImageNet for all experiments by default. The penultimate feature representations are used for constructing support prototypes and estimating structural reliability. All input images are resized to $224\times224$ and processed using the standard ImageNet normalization.

\begin{table}[t]
\centering
\begin{tabular}{lc}
\toprule
Parameter & Value \\
\midrule
Backbone & DenseNet-169 \\
Initialization & ImageNet pretrained \\
Optimizer & SGD \\
Base learning rate & $5 \times 10^{-3}$ \\
Momentum & 0.9 \\
Batch size & 32 \\
Training epochs & 50 \\
Weight decay & $5 \times 10^{-4}$ \\
Warmup epochs & 5 \\
Minimum learning rate & $1 \times 10^{-5}$ \\
\bottomrule
\end{tabular}
\caption{Backbone training configuration.}
\label{tab:backbone_config}
\end{table}

\subsubsection{Hyperparameters}
Below in Table~\ref{tab:hyperparameters} we report the hyperparameter settings used for \method in all experiments. The same hyperparameters are shared across all datasets and nonconformity-score families.

\begin{table}[H]
\centering
\begin{tabular}{lc}
\toprule
Parameter & Value \\
\midrule
Maximum tolerated quantile-grid spacing ($\rho$) & 0.05 \\
Bootstrap repetitions ($R$) & 128 \\
Prototype/confusion temperature ($\tau$) & 0.07 \\
Prototype affinity weight ($\lambda_p$) & 0.55 \\
Uncertainty penalty ($\gamma_u$) & 1.5 \\
Within-class penalty ($\gamma_v$) & 0.15 \\
\bottomrule
\end{tabular}
\caption{Experimental hyperparameters.}
\label{tab:hyperparameters}
\end{table}

The hyperparameters were chosen empirically in preliminary experiments and then fixed across all datasets and nonconformity-score families to avoid dataset-specific tuning.

\subsubsection{Random Seeds}

Four random seeds are used to capture the variability introduced by the random support/calibration sampling procedure. Unless otherwise stated, all experiments are repeated using four random seeds:
\[
\{10, 20, 42, 100\}.
\]
For each seed, all methods are evaluated on identical dataset splits to ensure fair comparisons.

\subsubsection{Software and Hardware}

All experiments are implemented in Python using PyTorch and standard Python libraries for model training, metric computation, and method evaluation. Experiments are conducted on one NVIDIA A100 GPU with CUDA acceleration.



\end{document}